\pdfoutput=1
\documentclass[10pt,journal,compsoc]{IEEEtran}
\usepackage{amsmath,amsfonts}
\usepackage{enumitem}
\usepackage{dsfont}
\usepackage{amsthm}
\usepackage{booktabs}
\usepackage{amssymb}
\usepackage{mathrsfs}
\usepackage{algorithm}
\usepackage{algpseudocode}
\usepackage{array}
\usepackage[caption=false,font=footnotesize,labelfont=sf,textfont=sf]{subfig}
\usepackage{textcomp}
\usepackage{stfloats}
\usepackage{placeins}
\usepackage{url}
\usepackage{graphicx}
\usepackage{xcolor}
\usepackage[nocompress]{cite}
\newtheorem{remark}{Remark}

\newtheorem{theorem}{Theorem}
\newtheorem{corollary}{Corollary}
\newtheorem{assumption}{Assumption}

\newtheorem{proposition}{Proposition}
\usepackage[hidelinks]{hyperref}

\newcommand{\Exp}{\mathbb{E}}
\renewcommand{\d}{\mathrm{d}}
\DeclareMathOperator*{\argmin}{argmin} %
\DeclareMathOperator*{\argmax}{argmax} %
\DeclareMathOperator*{\svec}{\mathrm{svec}}
\DeclareMathOperator{\Cov}{Cov}

\newcommand{\MOG}[4]{\mathcal{M}\left(#1; #2, #3, #4\right)}

\newcommand{\MG}[3]{\mathcal{M}_{#2| #3}\left(#1 \right)}

\newcommand{\KL}{D_{\mathrm{KL}}}
\newcommand{\Ent}{\mathcal{H}}

\newcommand{\figuregroupdash}{%
  \makebox[0.90\linewidth]{%
    \color{black!35}%
    \leaders\hbox{\rule[0.5ex]{1em}{0.3pt}\hspace{0.45em}}\hfill\kern0pt}}

\begin{document}

\title{Natural Gradient Bayesian Filtering \\
with
Mixture of Gaussian Representation}

\author{Wenhan Cao, Haoning Wang, Zeju Sun, Liping Zhang, Stephen Shing-Toung Yau, and Shengbo Eben Li%
\IEEEcompsocitemizethanks{%
\IEEEcompsocthanksitem Wenhan Cao is with the School of Vehicle and Mobility, Tsinghua University, Beijing, China (e-mail: wenhan\_cao@outlook.com).
\IEEEcompsocthanksitem Haoning Wang and Liping Zhang are with the Department of Mathematical Sciences, Tsinghua University, Beijing, China (e-mail: whn22@mails.tsinghua.edu.cn; lipingzhang@tsinghua.edu.cn).
\IEEEcompsocthanksitem Zeju Sun is with Beijing Institute of Mathematical Sciences and Applications (BIMSA), Beijing, China (e-mail: sunzeju@bimsa.cn).
\IEEEcompsocthanksitem Stephen Shing-Toung Yau is with Beijing Institute of Mathematical Sciences and Applications (BIMSA) and the Department of Mathematical Sciences, Tsinghua University, Beijing, China (e-mail: yau@uic.edu).
\IEEEcompsocthanksitem Shengbo Eben Li is with the School of Vehicle and Mobility and the College of Artificial Intelligence, Tsinghua University, Beijing, China (e-mail: lishbo@tsinghua.edu.cn).
\IEEEcompsocthanksitem Corresponding author: Shengbo Eben Li.
}}

\markboth{Manuscript under review}%
{Cao \MakeLowercase{\textit{et al.}}: Natural Gradient Bayesian Filtering with Mixture of Gaussian Representation}

\IEEEtitleabstractindextext{%
\begin{abstract}
In nonlinear Bayesian filtering, a finite mixture of Gaussians (MOG) can
represent complex multimodal posteriors while retaining tractable Gaussian
computations within each component.  The natural gradient Gaussian
approximation (NANO) filter offers an effective approach to nonlinear state
estimation by directly optimizing the posterior mean and covariance over the
single-Gaussian family.  Extending this optimization framework to MOGs,
however, poses two fundamental challenges.  In prediction, the logarithm of
the mixture density couples the components, precluding a closed-form solution
to the mixture projection.  In the measurement update, redistributing weight
between coincident components leaves the marginal density unchanged,
rendering the Fisher information matrix singular and the natural gradient
ill-defined.  To address these challenges, we propose NANO-M, a natural
gradient Bayesian filter with a Gaussian mixture representation.  For
prediction, we derive a separable surrogate that decouples the intractable
mixture projection into independent Gaussian projections and a weight
optimization problem.  We show that its optimizer preserves the weights and
performs componentwise moment matching, and establish an explicit bound on
the approximation gap.  For the measurement update, we introduce the
component label into the Fisher geometry to distinguish components even when
their densities coincide.  We prove that the resulting joint Fisher
information matrix is positive definite and block diagonal in the interior of
the parameter space, yielding closed-form natural gradient recursions for all
mixture parameters.  We further establish local monotone descent and
stationarity of accumulation points under overlap-aware weight damping.
Experiments on four benchmarks show that NANO-M recovers the Kalman filter in
the linear--Gaussian case and outperforms its single-Gaussian counterpart and
Gaussian sum filters based on the extended and unscented Kalman filters on
the nonlinear tasks.
\end{abstract}

\begin{IEEEkeywords}
Bayesian filtering, state estimation, Gaussian mixture models, variational
inference, natural gradient descent, information geometry
\end{IEEEkeywords}}

\maketitle
\IEEEdisplaynontitleabstractindextext
\IEEEpeerreviewmaketitle

\IEEEraisesectionheading{\section{Introduction}\label{sec:introduction}}

\IEEEPARstart{S}{tate} estimation infers the state of a dynamical system from noisy measurements
and is fundamental to many engineering applications, such as robot localization
\cite{forster2017onmanifold}, spacecraft navigation \cite{mcelhoe1966assessment},
and target tracking \cite{reid1979algorithm}.  Bayesian filtering addresses this
problem by recursively computing the posterior distribution of the current
state given all available measurements \cite{sarkka2023bayesian}.  At each time
step, this recursion comprises prediction, which propagates the previous
posterior through the state transition model, and update, which incorporates
the latest measurement using Bayes' rule.  For linear--Gaussian systems,
Gaussian closure under linear transformations and conditioning enables the
Kalman filter to compute the exact posterior mean and covariance recursively
\cite{kalman1960new}.  For nonlinear or non-Gaussian systems, however, the
Bayesian recursion generally lacks a closed-form solution, and practical
filters rely on approximations of the filtering posterior
\cite{sorenson1971recursive}.

Generally, two widely used approaches to posterior approximation in nonlinear
filtering are particle methods and Gaussian approximations.  The former represents the
posterior by a weighted empirical distribution, allowing complex non-Gaussian
shapes to be approximated \cite{gordon1993novel}.  However, particle-weight
degeneracy and the large sample sizes often needed for accurate inference can
make this approach costly in real-time applications \cite{liu1998sequential}.
The latter represents the posterior by a Gaussian mean and covariance, offering
a compact alternative \cite{ito2000gaussian}.  Representative methods include
the extended Kalman filter (EKF) and the unscented Kalman filter (UKF), which
differ in how they approximate nonlinear models: the EKF uses
a local Taylor expansion, whereas the UKF uses statistical linear regression
implemented with deterministic sigma points
\cite{ito2000gaussian,julier2004unscented}.  Although these approximations permit
efficient Kalman-like recursions, they do not generally satisfy the exact
stationary point equations of the Gaussian variational update, as shown by the optimization
analysis in \cite{cao2024nano}.  This mismatch can lead to substantial estimation
errors under strong nonlinearities.

To address this mismatch, the natural gradient Gaussian approximation (NANO)
filter \cite{cao2024nano} casts prediction and update as two distinct Gaussian
optimization problems: prediction projects the propagated density onto the
Gaussian family and yields exact moment matching, whereas update directly
minimizes a variational objective over the posterior mean and covariance using
the natural gradient \cite{amari1998natural,martens2020new}.  Building on this
framework, an extension of NANO ensures that covariance iterates remain
positive definite through either a Gauss--Newton Hessian approximation or an
exponential update of the Cholesky factor \cite{zhang2025nanop}.  NANO-L extends this optimization
to Gaussian increments in the Lie algebra, enabling nonlinear robot state
estimation while preserving the underlying Lie group structure
\cite{zhang2025nanolie}.  An interpretation based on information geometry further
identifies the NANO update as steepest descent under the Fisher metric on the
Gaussian statistical manifold, obtained by embedding square roots of densities in
the unit sphere of the $L^2$ Hilbert space \cite{liu2026geometryaware}.

Despite these developments, NANO and its extensions still restrict the
posterior to a single Gaussian.  This representation cannot capture the
separated state hypotheses produced by nonlinear sensing, symmetry, or
ambiguous data association \cite{sorenson1971recursive,reid1979algorithm}.
A finite mixture of Gaussians (MOG) addresses this limitation by combining
components associated with different hypotheses and using their weights to
express relative plausibility, while retaining Gaussian computations within
each component \cite{sorenson1971recursive,alspach1972nonlinear}.  This
representation has long been used in Gaussian sum filters (GSFs), whose EKF
and UKF variants propagate and update individual components and determine
their weights from approximate measurement likelihoods
\cite{alspach1972nonlinear,luo2010scaled}.  Nevertheless, these variants retain
the approximation errors of their constituent Gaussian filters and do not
jointly optimize the component parameters and weights under a common
variational objective.  The pruning and merging used to control mixture growth
impose an additional approximation of the posterior density
\cite{runnalls2007reduction}.

Extending natural-gradient Bayesian filtering from the single-Gaussian family
to the MOG family is therefore a natural choice, but it faces three
challenges.  First, the prediction step has to project the propagated mixture
back onto the MOG family.  This projection involves the logarithm of a sum of
component densities and admits no closed-form solution.  Existing GSFs simply
propagate each component independently, and it is unclear how much this
simplification loses.  Second, mixture weights lie on a probability simplex,
whereas component means and covariances belong to Euclidean and
positive-definite matrix spaces; their optimization must respect these
different constraints within a shared filtering objective.  Third, when
components coincide, the same marginal density can be represented by
different parameter configurations, making the marginal Fisher information
singular \cite{yamazaki2003singularities,lin2019fast}.  These challenges call
for a tractable treatment of the mixture prediction and a joint geometric
formulation that admits well-defined natural-gradient directions for all
mixture parameters, together with an overlap-aware treatment of the weight
updates.

This paper addresses these challenges and develops NANO-M, a natural gradient
Bayesian filter with a Gaussian mixture representation.  Our contributions
are summarized as follows.
\begin{itemize}[leftmargin=*]
  \item We extend the optimization interpretation of Bayesian filtering from a
  single Gaussian to the finite MOG family, thereby defining prediction and
  update as two distinct variational projections over component means,
  covariances, and weights.  For the otherwise intractable prediction
  projection, we derive a separable lower surrogate together with an explicit
  bound on its gap from the original mixture objective.  We prove that the
  surrogate uniquely preserves the filtering weights and reduces the remaining
  optimization to independent forward KL Gaussian projections, whose solutions
  are componentwise moment matching.  The gap is governed by the probability
  weighted spread of the component density ratios, which
  characterizes when independent component propagation faithfully represents
  the full mixture projection.

  \item For the measurement update, the marginal MOG Fisher information is
  singular at nonidentifiable component configurations, so we instead
  construct the Fisher geometry of the joint distribution of the state and
  component label \cite{lin2019fast}.  We prove that this joint Fisher
  matrix is positive definite and block diagonal on the interior parameter
  domain.  In the natural and expectation coordinates of the component
  Gaussians and categorical weights, the joint natural gradient reduces exactly
  to ordinary gradients with respect to the component moments and independent
  weights, with each Gaussian direction scaled by the inverse mixture weight.
  This identity yields closed form recursions for the component precisions,
  means, and log weight ratios, which reduce to the Kalman update in the
  linear--Gaussian case.

  \item We establish local convergence of the joint natural gradient
  measurement update without assuming convexity of the mixture objective.
  Under Fisher relative smoothness and admissible step sizes, the objective
  decreases monotonically and every accumulation point is stationary.  The
  Fisher metric stationarity measure converges sublinearly, and a corresponding
  gradient domination condition strengthens this result to local linear
  convergence of the objective gap.
\end{itemize}

The remainder of this paper is organized as follows.
Section~\ref{sec.2} formulates the nonlinear Bayesian filtering problem and
reviews the Gaussian-sum approach.
Section~\ref{sec.Gaussian approximation} derives the bounded prediction
surrogate, the joint Fisher update of the component parameters and mixture
weights, and its local convergence guarantees.
Section~\ref{sec:discussion} discusses the relation to existing methods.
Section~\ref{sec:experiments} evaluates NANO-M through linear exactness,
nonlinear multimodality, and humanoid state estimation, followed by component
count and iteration ablations.  Section~\ref{sec:conclusion} summarizes the
findings and discusses future directions.

\textbf{Notation:} All vectors are column vectors.  The filtering time,
natural-gradient iteration, and mixture component are indexed by $t$, $i$,
and $k$, respectively.  The expectation of $g(x)$ under a density $p$ is
written $\Exp_{p}\{g(x)\}$, and $\Cov_{p}\{g(x)\}$ is the corresponding
covariance matrix.  The Kullback--Leibler (KL) divergence between two
distributions $p$ and $q$ is
$\KL(p\|q)=\Exp_{p}\{\log (p/q)\}$ \cite{kullback1951information},
$\Ent(p)=-\Exp_{p}\{\log p\}$ is the entropy of $p$, and
$\mathcal I(Z;X)$ is the mutual information between $Z$ and $X$.  The norm
$\|x\|=\sqrt{x^\top x}$ is the $\ell_2$-norm.  The Gaussian density with mean
$\mu$ and covariance $\Sigma$ is $\mathcal{N}(x;\mu,\Sigma)$, abbreviated as
$\mathcal{N}(\mu,\Sigma)$.  A generic $N$-component MOG is written as
$\MOG{x}{\pi}{\mu}{\Sigma}\triangleq\sum_{k=1}^N \pi^k \mathcal{N}(x; \mu^k, \Sigma^k)$,
where $\pi^k$, $\mu^k$, and $\Sigma^k$ are the weight, mean, and covariance
of component $k$.  In filtering equations, $\MG{x_t}{t}{t'}$ abbreviates the
MOG with parameters $(\pi_{t|t'},\hat x_{t|t'},P_{t|t'})$.  For symmetric
matrices, $A\preceq B$ ($A\prec B$) means that $B-A$ is positive semidefinite
(positive definite).  The operator $\svec(A)$ is the nonredundant, isometric
vectorization of a symmetric matrix $A$, $\operatorname{col}(\cdot)$ stacks
its arguments into a column vector, $\operatorname{blkdiag}(\cdot)$ forms a
block-diagonal matrix, $\mathds{1}\{\cdot\}$ is the indicator function, and
$\mathbb I_d$ is the $d$-dimensional identity matrix.

\section{Problem Statement}\label{sec.2}
Consider the following discrete-time stochastic system:
\begin{equation}\label{eq.SSM}
  \begin{aligned}
    x_{t+1} &= f(x_t)+\xi_t,
    \\
    y_t &= h(x_t) + \zeta_t,
  \end{aligned}
\end{equation}
where $x_t \in \mathbb{R}^n$ is the system state and $y_t \in \mathbb{R}^m$ is the noisy measurement. The mapping ${f}: \mathbb{R}^n \to \mathbb{R}^n$ is the transition function, and ${h}: \mathbb{R}^n \to \mathbb{R}^m$ is the measurement function. The random variables ${\xi}_t \in \mathbb{R}^n$ and ${\zeta}_t \in \mathbb{R}^m$ are the process noise and measurement noise, respectively. The initial state \(x_0\), the process noises \(\{\xi_t\}\), and the measurement noises \(\{\zeta_t\}\) are mutually independent, and \(\{\xi_t\}\) and \(\{\zeta_t\}\) are each independent and identically distributed across time. Known inputs and time-varying models are covered by letting $f$ and $h$ depend on $t$; we omit this dependence because it does not affect any derivation.

The state-space model in \eqref{eq.SSM} can equivalently be expressed as the following hidden Markov model (HMM):
\begin{equation}\label{eq.HMM}
  \begin{aligned}
    x_{0} &\sim p(x_0),
    \\
    x_{t} &\sim p(x_t|x_{t-1}),
    \\
    y_{t} &\sim p(y_t|x_{t}).
  \end{aligned}
\end{equation}
Here, $p(x_t|x_{t-1})$ and $p(y_{t}|x_{t})$ are the transition and measurement densities, respectively, and $p(x_0)$ is the initial-state distribution. For instance, the linear transition model \(x_t = Ax_{t-1} + \xi_{t-1}\) with \(\xi_{t-1} \sim \mathcal{N}(0, Q)\) corresponds to the transition density \(p(x_t|x_{t-1}) = \mathcal{N}(x_t; Ax_{t-1}, Q)\).

The objective of state estimation is to infer $x_t$ from the measurements
$y_{1:t}\triangleq\{y_1,\dots,y_t\}$.  We first compute the filtering posterior
$p(x_t|y_{1:t})$ and then take its mean as the point estimate
$\hat{x}_{t|t}$, which is optimal under the minimum mean square error (MMSE)
criterion.  Bayesian filtering computes this posterior recursively through
prediction and update \cite{sarkka2023bayesian}:
\begin{subequations}\label{eq.BF}
  \begin{align}
    p(x_t|y_{1:t-1}) &= \int p(x_t|x_{t-1}) p(x_{t-1}|y_{1:t-1}) \d x_{t-1}, \label{eq.prediction}
    \\
    p(x_t|y_{1:t}) &= \frac{p(y_t|x_t) p(x_t|y_{1:t-1})}{\int p(y_t|x_t) p(x_t|y_{1:t-1}) \d x_t }.
    \label{eq.update}
  \end{align}
\end{subequations}
The prediction step \eqref{eq.prediction}, also known as the
Chapman--Kolmogorov equation, propagates the previous posterior through the
transition model to obtain the prior $p(x_t|y_{1:t-1})$.  The update step
\eqref{eq.update} then incorporates the new measurement through Bayes' rule,
with $p(y_t|x_t)$ serving as the likelihood.

For nonlinear or non-Gaussian models, \eqref{eq.prediction} and
\eqref{eq.update} generally do not admit closed-form solutions, so practical
filters restrict the filtering posterior to a tractable family
\cite{sarkka2023bayesian,chen2003bayesian}.  A weighted particle
representation is flexible but may require many particles and suffers from
weight degeneracy \cite{gordon1993novel,liu1998sequential}.  A single Gaussian
$\mathcal N(x_t;\hat x_t,P_t)$ is compact and supports efficient recursions,
but it cannot represent separated modes and approximates skewed or
heavy-tailed posteriors poorly \cite{ito2000gaussian,julier2004unscented}.
To balance representational capacity and computational cost, we adopt a
finite MOG \cite{sorenson1971recursive,alspach1972nonlinear}:
\begin{equation}\nonumber
p(x_t|y_{1:t}) \approx \sum_{k=1}^{N}\pi_t^{k}\mathcal{N}(x_t;\hat{x}_t^{k},P_t^{k}).
\end{equation}
Here, $N$ is the number of components, and $\pi_t^k$, $\hat x_t^k$, and $P_t^k$
are the weight, mean, and covariance of component $k$.  The weights satisfy
$\pi_t^k\geq0$ and $\sum_{k=1}^N\pi_t^k=1$, and each covariance satisfies
$P_t^k\succ0$.  The MMSE estimate associated with this approximation is the
weighted component mean, $\hat x_{t|t}=\sum_{k=1}^N\pi_t^k\hat x_t^k$.

The classical filter built on this representation is the Gaussian sum filter
\cite{sorenson1971recursive,alspach1972nonlinear}.  Its prediction step
propagates each component through the dynamics with a single-Gaussian filter
such as the EKF or UKF and keeps the weights fixed,
\begin{equation}\nonumber
\mathcal{N}(\hat{x}_{t-1|t-1}^{k},P_{t-1|t-1}^{k}) \mapsto  \mathcal{N}(\hat{x}_{t|t-1}^{k},P_{t|t-1}^{k}).
\end{equation}
Its update step applies a Kalman-type correction to each component,
\begin{equation}\nonumber
\mathcal{N}(\hat{x}_{t|t-1}^{k},P_{t|t-1}^{k}) \mapsto  \mathcal{N}(\hat{x}_{t|t}^{k},P_{t|t}^{k}),
\end{equation}
and reweights the components by their measurement likelihoods,
\begin{equation}\label{eq:gsf-weight}
\pi_{t|t}^{k}=\frac{\pi_{t|t-1}^{k}\ell_t^{k}}
{\sum_{k'=1}^{N}\pi_{t|t-1}^{k'}\ell_t^{k'}},
\qquad \ell_t^{k}\approx\mathcal N(y_t;\hat y_t^{k},S_t^{k}).
\end{equation}
Here, $\ell_t^k=\int p(y_t|x_t)\,
\mathcal N(x_t;\hat x_{t|t-1}^k,P_{t|t-1}^k)\,\d x_t$ is the marginal
likelihood of the current measurement under predicted component $k$, and
$\hat y_t^k\in\mathbb R^m$ and $S_t^k\in\mathbb R^{m\times m}$ are the
approximate mean and covariance of the corresponding predicted measurement,
computed by EKF linearization or UKF sigma points.

However, EKF- and UKF-based GSFs inherit the linearization or
moment-approximation errors of their constituent filters.  Their component
updates do not generally satisfy the stationary-point equations of the
Gaussian variational update \cite{cao2024nano}.  A mixture representation
alone therefore does not resolve this optimization mismatch.  This motivates
our central problem: how can
the Bayesian recursion \eqref{eq.BF} be approximated within the MOG family
through a unified variational formulation that jointly optimizes the
component means, covariances, and weights?

\section{Method}\label{sec.Gaussian approximation}

\subsection{Optimization Viewpoint of Bayesian Filtering}
To establish an optimality criterion for the mixture representation, we first
formulate the Bayesian recursion \eqref{eq.BF} as variational problems.
Following the optimization perspective of NANO filter and generalized Bayesian
inference \cite{cao2024nano,bissiri2016general,knoblauch2019generalized}, we
express prediction and update as optimizations over probability densities
that become finite-dimensional when restricted to the MOG family.

\begin{proposition}\label{prop.optimization}
  The prior distribution is the maximizer of the variational problem
  \begin{equation}\label{eq.BF prediction optimizaton}
    \begin{aligned}
      p(x_t|y_{1:t-1}) = \argmax_{q(x_t)}
      \Exp_{p(x_{t-1}|y_{1:t-1})} \Exp_{p(x_t|x_{t-1})}\left\{
        \log{q(x_t)}
      \right\},
    \end{aligned}
  \end{equation}
  and the posterior distribution is the minimizer of the functional
  \begin{equation}\label{eq.BF update optimizaton}
    \begin{aligned}
      p(x_t|y_{1:t}) = \argmin_{q(x_t)} \big\{&\Exp_{q(x_t)} \left\{-\log{p(y_t|{x}_t)}\right\} \\
      &+ \KL\left(q(x_t) \,\|\, p(x_t|y_{1:t-1})\right) \big\},
    \end{aligned}
  \end{equation}
  where, in both problems, $q$ ranges over all probability densities on
  $\mathbb{R}^n$.
\end{proposition}

\begin{proof}
By \eqref{eq.prediction}, the nested expectation in
\eqref{eq.BF prediction optimizaton} is an expectation under the prior and
equals
\[
\begin{aligned}
\Exp_{p(x_t|y_{1:t-1})}\{\log q(x_t)\}
={}&-\KL\big(p(x_t|y_{1:t-1})\,\|\,q(x_t)\big)\\
&-\Ent\big(p(x_t|y_{1:t-1})\big).
\end{aligned}
\]
Prediction therefore minimizes the forward KL divergence from the prior and
attains its optimum at $q(x_t)=p(x_t|y_{1:t-1})$
\cite{csiszar1975idivergence}.
The objective in \eqref{eq.BF update optimizaton} equals
$\KL(q(x_t)\|p(x_t|y_{1:t}))$ up to a constant independent of $q$, so its
minimizer is the Bayesian posterior
\cite{donsker1975asymptotic,bissiri2016general}.
\end{proof}

The search in \eqref{eq.BF prediction optimizaton}--\eqref{eq.BF update optimizaton}
ranges over all probability densities.  For a finite-dimensional approximation,
we restrict $q$ to the $N$-component MOG family:
\begin{equation}\nonumber
  \begin{aligned}
    p(x_t|y_{1:t-1}) &\approx \MG{x_t}{t}{t-1}
    \triangleq\sum_{k=1}^{N} \pi^k_{t|t-1} \mathcal{N}(\hat{x}^k_{t|t-1}, P_{ t|t-1}^k),
    \\
    p(x_t|y_{1:t}) &\approx \MG{x_t}{t}{t}
    \triangleq\sum_{k=1}^{N} \pi_{t|t}^k \mathcal{N}(\hat{x}^k_{t|t}, P_{t|t}^k).
  \end{aligned}
\end{equation}
The number of components $N$ is prescribed and shared by the predicted and
updated mixtures.  We collect the weights in
$\pi_{t|t'} \triangleq [\pi^1_{t|t'},\ldots,\pi^N_{t|t'}]^{\top}$ and write
$\hat{x}_{t|t'} \triangleq \{\hat{x}^k_{t|t'}\}_{k=1}^{N}$ and
$P_{t|t'} \triangleq \{P^k_{t|t'}\}_{k=1}^{N}$ for the component means and
covariances, with $t'\in\{t-1,t\}$.

With this restriction, the variational problems \eqref{eq.BF prediction optimizaton}--\eqref{eq.BF update optimizaton} reduce to finite-dimensional optimization over the MOG parameters:
\begin{subequations}\label{eq.Gaussian optimization}
\begin{align}
      &\left\{\pi_{t|t-1}, \hat{x}_{t|t-1}, P_{t|t-1} \right\} =\argmax_{\left\{\pi_t, \hat{x}_{t}, P_t \right\}}
      L\left(\pi_t, \hat{x}_{t}, P_t \right), \nonumber
      \\
      &L=\Exp_{\MG{x_{t-1}}{t-1}{t-1}} \Exp_{p(x_t|x_{t-1})} \left\{
      \log{\MOG{x_t}{\pi_t}{\hat{x}_t}{P_t}}\right\}, \label{eq.Gaussian optimization prediction}
      \\
      &\left\{\pi_{t|t}, \hat{x}_{t|t}, P_{t|t} \right\} = \argmin_{\left\{\pi_t, \hat{x}_{t}, P_t \right\}} J\left(\pi_t, \hat{x}_{t}, P_t \right), \nonumber
      \\
      &J = \KL\left(\MOG{x_t}{\pi_t}{\hat{x}_t}{P_t} \,\|\, \MG{x_{t}}{ t}{t-1}\right)
      \nonumber
      \\
      &\quad \quad  -\Exp_{\MOG{x_t}{\pi_t}{\hat{x}_t} {P_t}} \big\{\log{p(y_t|{x}_t)}\big\}.\label{eq.Gaussian optimization update}
    \end{align}
  \end{subequations}
Here, $L$ and $J$ are the prediction and update objectives, respectively.
Maximizing $L$ projects the distribution propagated from the previous MOG
posterior onto the MOG family in the forward KL direction.  Minimizing $J$
balances the expected negative log-likelihood against KL deviation from the
predicted MOG prior.  Together, \eqref{eq.Gaussian optimization} provides the
optimality criteria for the component means, covariances, and weights used
in the following derivations.

\subsection{Optimization of Prediction Step}\label{sec.stationary points of L}

Direct optimization of \eqref{eq.Gaussian optimization prediction} couples
the mixture components through the logarithm of their summed density.  We
derive bounds that yield a separable prediction surrogate and quantify its
gap from the original objective.

Let the posterior at time $t-1$ be the MOG $\MG{x_{t-1}}{t-1}{t-1}$.  By the
Chapman--Kolmogorov equation \eqref{eq.prediction}, the predicted density is
the mixture
\begin{equation}\label{eq.MOG prediction step}
  \begin{aligned}
    p(x_t|y_{1:t-1})
    &= \sum_{k=1}^{N}\pi_{t-1|t-1}^k\, p^k(x_t|y_{1:t-1}),\\
    p^k(x_t|y_{1:t-1})
    &\triangleq \int p(x_t|x_{t-1})\,
    \mathcal N^k_{t-1|t-1}(x_{t-1})\,\d x_{t-1},
  \end{aligned}
\end{equation}
where $\mathcal N^k_{t-1|t-1}(x_{t-1})\triangleq
\mathcal N(x_{t-1};\hat x^k_{t-1|t-1},P_{t-1|t-1}^k)$ and
$p^k(x_t|y_{1:t-1})$ is the density propagated from the $k$-th posterior
component, which is generally non-Gaussian.
The bounds below concern the density propagated from the preceding MOG
approximation, not the filtering error accumulated at earlier time steps.

The next result provides a tractable surrogate for $L$ that separates (i) component-wise approximation and (ii) mixture-weight deviation.

\begin{proposition}\label{prop:prediction-lower}
  The prediction objective $L$ is lower bounded by
  \begin{equation}\label{eq:prop-lower}
    L(\pi_t,\hat x_t,P_t)\ge L_{\mathrm{lb}}(\pi_t,\hat x_t,P_t),
  \end{equation}
  where
  \begin{equation}\label{eq:Ll-unified}
    \begin{aligned}
      &L_{\mathrm{lb}} \triangleq \\
      &-\sum_{k=1}^{N}\pi_{t-1|t-1}^k\,
      \KL\!\left(p^k(x_t|y_{1:t-1})\,\middle\|\,\mathcal{N}(x_t;\hat x_t^k,P_t^k)\right) \\
      &-\KL(\pi_{t-1|t-1}\|\pi_t)
      -\Ent\big(p(x_t|y_{1:t-1})\big).
    \end{aligned}
  \end{equation}
\end{proposition}

\begin{proof}
From \eqref{eq.Gaussian optimization prediction} and
\eqref{eq.MOG prediction step},
\begin{equation}\label{eq:CE-VS-RE-unified}
\begin{aligned}
L={}&-\KL\!\left(p(x_t|y_{1:t-1})\,\middle\|\,
\MOG{x_t}{\pi_t}{\hat x_t}{P_t}\right)\\
&-\Ent\bigl(p(x_t|y_{1:t-1})\bigr).
\end{aligned}
\end{equation}
Both arguments of the KL divergence are $N$-component mixtures, and the
log-sum inequality \cite{cover2006elements} applied componentwise gives the
chain-rule bound \cite{do2003fast,hershey2007approximating}
\begin{equation}\label{eq:logsum-step-unified}
\begin{aligned}
&\KL\!\left(p(x_t|y_{1:t-1})\,\middle\|\,
\MOG{x_t}{\pi_t}{\hat x_t}{P_t}\right)\\
&\leq \sum_{k=1}^{N}\pi_{t-1|t-1}^k
\KL\!\left(p^k(x_t|y_{1:t-1})\,\middle\|\,
\mathcal N(x_t;\hat x_t^k,P_t^k)\right)\\
&\quad +\KL(\pi_{t-1|t-1}\|\pi_t).
\end{aligned}
\end{equation}
Substituting \eqref{eq:logsum-step-unified} into
\eqref{eq:CE-VS-RE-unified} yields \eqref{eq:prop-lower}.
\end{proof}

The bound $L_{\mathrm{lb}}$ decomposes into three interpretable terms.
The entropy term depends only on the propagated predicted density $p(x_t|y_{1:t-1})$ and is constant with respect to $(\pi_t,\hat x_t,P_t)$.
The first KL term measures the component-wise mismatch between each propagated density $p^k(x_t|y_{1:t-1})$ and its Gaussian surrogate $\mathcal{N}(x_t;\hat x_t^k,P_t^k)$.
The second KL term penalizes deviations of the optimized weights $\pi_t$ from the previous-step weights $\pi_{t-1|t-1}$.
Therefore, maximizing the surrogate $L_{\mathrm{lb}}$ encourages weight preservation and focuses optimization effort on $(\hat x_t^k,P_t^k)$.

\begin{corollary}\label{cor:pi-opt-Ll}
Maximizing $L_{\mathrm{lb}}$ in \eqref{eq:Ll-unified} with respect to $\pi_t$
subject to $\pi_t^k\geq0$ and $\sum_{k=1}^{N}\pi_t^k=1$ yields the unique optimizer
\[
\pi_t^\star=\pi_{t-1|t-1}.
\]
\end{corollary}
\begin{proof}
For fixed component means and covariances, the only weight-dependent term
in \eqref{eq:Ll-unified} is
$-\KL(\pi_{t-1|t-1}\|\pi_t)$.  Hence
\[
\begin{aligned}
&L_{\mathrm{lb}}(\pi_{t-1|t-1},\hat x_t,P_t)
-L_{\mathrm{lb}}(\pi_t,\hat x_t,P_t)\\
&\qquad=\KL(\pi_{t-1|t-1}\|\pi_t)\geq0.
\end{aligned}
\]
Equality on the probability simplex holds if and only if
$\pi_t=\pi_{t-1|t-1}$, which proves uniqueness.
\end{proof}

Corollary~\ref{cor:pi-opt-Ll} shows that the surrogate prediction preserves
the previous weights, leaving independent Gaussian projections for the
propagated components.  These projections can be solved in closed form.

\begin{corollary}\label{cor:moment-matching}
Suppose that every propagated component $p^k(x_t|y_{1:t-1})$ with
$\pi_{t-1|t-1}^k>0$ has finite second moments and a positive-definite
covariance.  Then $L_{\mathrm{lb}}$ has the unique maximizer
\begin{equation}\label{eq:moment-matching}
\begin{aligned}
\pi_{t|t-1}^k&=\pi_{t-1|t-1}^k,\\
\hat x_{t|t-1}^k&=\Exp_{p^k(x_t|y_{1:t-1})}\{x_t\},\\
P_{t|t-1}^k&=\Cov_{p^k(x_t|y_{1:t-1})}\{x_t\}.
\end{aligned}
\end{equation}
In particular, for the model \eqref{eq.SSM} with zero-mean process noise of
covariance $Q$,
\begin{equation}\label{eq:moment-matching-additive}
\begin{aligned}
\hat x_{t|t-1}^k&=\Exp_{\mathcal N^k_{t-1|t-1}}\{f(x_{t-1})\},\\
P_{t|t-1}^k&=\Cov_{\mathcal N^k_{t-1|t-1}}\{f(x_{t-1})\}+Q.
\end{aligned}
\end{equation}
\end{corollary}
\begin{proof}
The weights follow from Corollary~\ref{cor:pi-opt-Ll}.  The remaining terms
of \eqref{eq:Ll-unified} decouple into $N$ forward KL projections.  Let $m^k$
and $C^k$ be the mean and covariance of $p^k(x_t|y_{1:t-1})$.  Then
\[
\begin{aligned}
&\KL\!\left(p^k\,\middle\|\,\mathcal N(\hat x_t^k,P_t^k)\right)
=\tfrac12\log\det P_t^k
+\tfrac12\operatorname{tr}\!\big[(P_t^k)^{-1}C^k\big]\\
&\quad
+\tfrac12(m^k-\hat x_t^k)^\top(P_t^k)^{-1}(m^k-\hat x_t^k)+\mathrm{const},
\end{aligned}
\]
where the constant does not depend on $(\hat x_t^k,P_t^k)$.  The quadratic
term vanishes if and only if $\hat x_t^k=m^k$, and
$\log\det P_t^k+\operatorname{tr}[(P_t^k)^{-1}C^k]$ is uniquely minimized
over $P_t^k\succ0$ at $P_t^k=C^k$, which proves \eqref{eq:moment-matching}.
Under \eqref{eq.SSM}, $x_t=f(x_{t-1})+\xi_{t-1}$ with $\xi_{t-1}$ independent
of $x_{t-1}$, which gives \eqref{eq:moment-matching-additive}.
\end{proof}

Corollary~\ref{cor:moment-matching} indicates that each Gaussian projection
is solved by moment matching, which coincides with the prediction step of the
NANO filter \cite{cao2024nano} when $N=1$.  In other words, the surrogate
prediction is the component-wise propagation used in GSFs, except that the
exact moments in \eqref{eq:moment-matching-additive} are used instead of the
linearized ones.  In practice, the Gaussian integrals in
\eqref{eq:moment-matching-additive} can be approximated by the unscented or
cubature rule \cite{julier2004unscented,arasaratnam2009cubature}.  Next, we
quantify the gap between $L$ and $L_{\mathrm{lb}}$.

\begin{proposition}\label{prop:prediction-upper}
  For strictly positive mixture weights and component densities, define the
  component density ratios and their spread
  \begin{equation}\label{eq:def-a-b-unified}
    \begin{aligned}
      \beta_t^k(x_t)&\triangleq
      \frac{\pi_{t-1|t-1}^k\, p^k(x_t|y_{1:t-1})}
      {\pi_t^k\,\mathcal{N}(x_t;\hat x_t^k,P_t^k)},\\
      \kappa_t(x_t)&\triangleq
      \frac{\max_k\beta_t^k(x_t)}{\min_k\beta_t^k(x_t)}\geq1.
    \end{aligned}
  \end{equation}
  Then the surrogate gap satisfies
  \begin{equation}\label{eq:prop-upper}
  \begin{aligned}
    0\leq L-L_{\mathrm{lb}}
    &\leq\Exp_{p(x_t|y_{1:t-1})}\!\left\{
    \log\frac{[1+\kappa_t(x_t)]^2}{4\kappa_t(x_t)}\right\}\\
    &\leq\Exp_{p(x_t|y_{1:t-1})}\!\left\{
    \frac{[\kappa_t(x_t)-1]^2}{4\kappa_t(x_t)}\right\}.
  \end{aligned}
  \end{equation}
\end{proposition}

\begin{proof}
Write $p=p(x_t|y_{1:t-1})$, $q=\MOG{x_t}{\pi_t}{\hat x_t}{P_t}$, and
define the conditional component probabilities
\[
r^k=\frac{\pi_{t-1|t-1}^kp^k}{p},\qquad
\widetilde r^k=\frac{\pi_t^k\mathcal N(x_t;\hat x_t^k,P_t^k)}{q}.
\]
Expanding \eqref{eq:Ll-unified} and subtracting it from $L$ gives
\begin{equation}\label{eq:gap-KL-upper-revised}
L-L_{\mathrm{lb}}
=\int p(x_t|y_{1:t-1})
\sum_{k=1}^{N}r^k(x_t)\log\frac{r^k(x_t)}{\widetilde r^k(x_t)}\,\d x_t,
\end{equation}
which is the KL divergence between the two conditional component
distributions averaged under the predicted density.  For fixed $x_t$, the ratios in
\eqref{eq:def-a-b-unified} satisfy
\[
\frac{r^k}{\widetilde r^k}=\beta_t^k\frac{q}{p},
\qquad \frac{q}{p}=\sum_{k=1}^{N}\frac{r^k}{\beta_t^k}.
\]
Jensen's inequality for the concave logarithm, which is the
KL--$\chi^2$ bound of \cite{sason2016fdivergence}, followed by the
weighted Kantorovich inequality \cite{householder1965kantorovich} gives
\[
\begin{aligned}
\sum_{k=1}^{N}r^k\log\frac{r^k}{\widetilde r^k}
&\leq\log\left[\left(\sum_{k=1}^{N}r^k\beta_t^k\right)
\left(\sum_{k=1}^{N}\frac{r^k}{\beta_t^k}\right)\right]\\
&\leq\log\frac{(\max_k\beta_t^k+\min_k\beta_t^k)^2}
{4\max_k\beta_t^k\min_k\beta_t^k}
=\log\frac{(1+\kappa_t)^2}{4\kappa_t}.
\end{aligned}
\]
Integrating this pointwise bound in \eqref{eq:gap-KL-upper-revised} proves
the first upper bound in \eqref{eq:prop-upper}, and $\log u\leq u-1$ proves
the second.
\end{proof}

Proposition~\ref{prop:prediction-upper} bounds the surrogate gap
$L-L_{\mathrm{lb}}$ through the relative spread of the component density
ratios.  The pointwise correction in \eqref{eq:prop-upper} vanishes when
$\kappa_t(x_t)=1$ and is small when $\kappa_t(x_t)$ is close to one.
Since this correction is averaged under the predicted density, the bound
depends on the probability-weighted spread of these ratios.  In particular,
when $N=1$, we have $\kappa_t(x_t)=1$ and both bounds are exact.

With the weight-preserving rule in Corollary~\ref{cor:pi-opt-Ll}, the weight
factors in \eqref{eq:def-a-b-unified} cancel.  Each $\beta_t^k(x_t)$ therefore
measures the relative density distortion between the propagated component
$p^k(x_t|y_{1:t-1})$ and its Gaussian approximation.
Similar ratios across components indicate that Gaussian prediction preserves
their relative contributions to the predictive density, yielding a small
correction term in \eqref{eq:prop-upper}.

For affine dynamics with Gaussian process noise, exact propagation of the
component means and covariances gives $\beta_t^k(x_t)=1$ for all $k$.
Weakly nonlinear dynamics can also leave the propagated components close
to Gaussian, whereas strong nonlinear distortion or non-Gaussian process
noise can produce unequal approximation errors and a larger ratio spread.
In the approximate case, however, closeness in the central regions alone
does not ensure a small integral correction, since relative-density
discrepancies in the tails may still make the bound conservative.  This is
also why the logarithmic bound in \eqref{eq:prop-upper} is stated first.  It
grows only logarithmically with $\kappa_t(x_t)$, while the second bound may
even be infinite when the tails of a propagated component and its Gaussian
approximation differ.  Note that both bounds hold for the worst case over
the conditional component probabilities, and the exact gap is given by
\eqref{eq:gap-KL-upper-revised}.

\subsection{Optimization of Update Step}\label{sec.stationary points of J}

The update objective \eqref{eq.Gaussian optimization update} couples the
component means, covariances, and weights through the logarithm of the
mixture density.  With $q(x_t)=\MOG{x_t}{\pi_t}{\hat{x}_t}{P_t}$, it can be
written as
\begin{equation}\label{eq.explict form of J}
\begin{aligned}
J\left(\pi_t, \hat{x}_{t}, P_t\right)
=\Exp_{q(x_t)}\big\{&\log q(x_t)-\log \MG{x_{t}}{ t}{t-1}\\
&-\log{p(y_t|x_t)}\big\}.
\end{aligned}
\end{equation}

Natural-gradient descent defines the steepest local direction in the Fisher
metric and equips the statistical model with a coordinate-invariant local
geometry
\cite{amari1998natural,martens2020new}.  For a single component ($N=1$),
the method reduces to the original NANO filter, whose natural-gradient
updates provide local inner-loop convergence and filter stability under
the regularity conditions established in \cite{cao2024nano}.
For $N>1$, the MOG representation can retain multiple posterior modes
that a single Gaussian cannot represent.

Extending natural-gradient filtering to the MOG family requires a suitable
Fisher geometry and a weight parameterization that respects the probability
simplex.  The marginal Fisher information of
$q(x_t)=\MOG{x_t}{\pi_t}{\hat{x}_t}{P_t}$ is singular at nonidentifiable
configurations, for example when
$(\hat x_t^1,P_t^1)=(\hat x_t^2,P_t^2)$: redistributing weight between
these two components leaves $q(x_t)$ unchanged
\cite{yamazaki2003singularities,lin2019fast}.  The weights also satisfy
$\pi_t^k\geq0$ and $\sum_{k=1}^N\pi_t^k=1$.
To obtain a nonsingular Fisher geometry on the interior parameter domain
and incorporate these weight constraints, we instead introduce a latent
component label $Z_t\in\{1,\ldots,N\}$ and use the joint distribution
$q(x_t,z_t=k)=\pi_t^k\mathcal N(x_t;\hat x_t^k,P_t^k)$
\cite{lin2019fast}.

For each Gaussian component, define the natural parameters $\eta_t^k$
and the conditional expectation parameters $\tau_t^k$ as
\begin{equation}\nonumber
\begin{aligned}
\eta_t^k&=\operatorname{col}\!\left((P_t^k)^{-1}\hat x_t^k,
\svec\!\left[-\tfrac12(P_t^k)^{-1}\right]\right),\\
\tau_t^k&=\operatorname{col}\!\left(\hat x_t^k,
\svec\!\left[P_t^k+\hat x_t^k(\hat x_t^k)^\top\right]\right).
\end{aligned}
\end{equation}
Here, $\eta_t^k$ contains the precision-weighted mean and the negative
half-precision matrix, whereas $\tau_t^k$ contains the mean and the second
moment; $\svec$ retains each off-diagonal entry of a symmetric matrix once
and scales it by $\sqrt{2}$.  With the Gaussian sufficient statistic
$s_{\rm G}(x)=\operatorname{col}(x,\svec(xx^\top))$, we have
$\log\mathcal N(x;\hat x_t^k,P_t^k)=(\eta_t^k)^\top s_{\rm G}(x)-A(\eta_t^k)$
up to a constant, with log-partition function $A$, and
$\tau_t^k=\Exp_{\mathcal N(x_t;\hat x_t^k,P_t^k)}\{s_{\rm G}(x_t)\}
=\nabla A(\eta_t^k)$
\cite{wainwright2008graphical,khan2023bayesian}.
For the weights, let $\lambda_t=[\log(\pi_t^1/\pi_t^N),\ldots,
\log(\pi_t^{N-1}/\pi_t^N)]^\top$ and
$\bar\pi_t=[\pi_t^1,\ldots,\pi_t^{N-1}]^\top$ be the log-weight ratios and the
independent probability coordinates, respectively; the map
$\lambda_t\mapsto\pi_t$ is the softmax, so any $\lambda_t\in\mathbb R^{N-1}$
gives feasible weights.  Collect the component natural parameters and the
log-weight ratios into
$\theta_t=\operatorname{col}(\eta_t^1,\ldots,\eta_t^N,\lambda_t)$.
The joint Fisher information matrix in these coordinates is
\begin{equation}\nonumber
\mathcal{F}_{x,z}(\theta_t)=\Exp_{q(x_t,z_t)}\left\{
\nabla_{\theta_t}\log q(x_t,z_t)\,
\nabla_{\theta_t}\log q(x_t,z_t)^\top\right\},
\end{equation}
which differs in general from the Fisher information matrix of the marginal
$q(x_t)$.

\begin{proposition}\label{prop.NGD-equivalence}
If every $P_t^k\succ0$ and $\pi_t^k>0$, then, for
$G_t^k=\partial\tau_t^k/\partial(\eta_t^k)^\top$ and
$G_t^\pi=\operatorname{diag}(\bar\pi_t)-\bar\pi_t\bar\pi_t^\top$,
\begin{equation}\label{eq:block-fisher}
\mathcal F_{x,z}(\theta_t)
=\operatorname{blkdiag}\!\left(\{\pi_t^kG_t^k\}_{k=1}^N,G_t^\pi\right)\succ0.
\end{equation}
Moreover,
\begin{equation}\label{eq.prop-chain-rule}
\mathcal F_{x,z}^{-1}\nabla_{\theta_t}J
=\operatorname{col}\!\left(\left\{(1/\pi_t^k) \, \nabla_{\tau_t^k}J\right\}_{k=1}^N,
\nabla_{\bar\pi_t}J\right),
\end{equation}
where $\nabla_{\bar\pi_t}J$ holds all conditional component moments fixed
and uses $\pi_t^N=1-\sum_{k<N}\pi_t^k$.
\end{proposition}

\begin{proof}
Omit the time index and let $\iota_k(z)=\mathds{1}\{z=k\}$ and
$\bar\iota(z)=(\iota_1(z),\ldots,\iota_{N-1}(z))^\top$.  Since
$\log q(x,z)=\sum_{k}\iota_k(z)[\log\pi^k+\log\mathcal N(x;\hat x^k,P^k)]$,
the scores of the joint distribution are
\[
\begin{aligned}
\nabla_{\eta^k}\log q(x,z)&=\iota_k(z)\,[s_{\rm G}(x)-\tau^k],\\
\nabla_{\lambda}\log q(x,z)&=\bar\iota(z)-\bar\pi.
\end{aligned}
\]
Given $z=k$, the vector $s_{\rm G}(x)-\tau^k$ has zero mean and covariance
$\nabla^2A(\eta^k)=G^k$, and $\iota_k\iota_{k'}=0$ for $k\neq k'$.  Hence
\[
\begin{aligned}
\Exp_q\{\nabla_{\eta^k}\log q\,\nabla_{\eta^{k'}}\log q^\top\}
&=\mathds{1}\{k=k'\}\,\pi^kG^k,\\
\Exp_q\{\nabla_{\eta^k}\log q\,\nabla_{\lambda}\log q^\top\}&=0,\\
\Exp_q\{\nabla_{\lambda}\log q\,\nabla_{\lambda}\log q^\top\}
&=\operatorname{diag}(\bar\pi)-\bar\pi\bar\pi^\top=G^\pi.
\end{aligned}
\]
This proves the block structure in \eqref{eq:block-fisher}.  Each $G^k$ is
positive definite because the Gaussian family is minimal, and $G^\pi$ is
positive definite for interior categorical weights
\cite{wainwright2008graphical}.  Because $J$ depends on $\eta^k$ only through
$\tau^k$ and on $\lambda$ only through $\bar\pi$, the chain rule gives
$\nabla_{\eta^k}J=G^k\nabla_{\tau^k}J$ and
$\nabla_\lambda J=G^\pi\nabla_{\bar\pi}J$.  Multiplication by the inverse
blocks $(\pi^kG^k)^{-1}$ and $(G^\pi)^{-1}$ yields
\eqref{eq.prop-chain-rule}.
\end{proof}

Thus the joint natural-gradient step \cite{amari1998natural,martens2020new}
with step size $\alpha_i>0$ is
\begin{equation}\label{eq.NGD-simplified}
\theta_t(i+1)=\theta_t(i)-\alpha_i\mathcal F_{x,z}(\theta_t(i))^{-1}
\nabla_{\theta_t}J(\theta_t(i)),
\end{equation}
whose Gaussian and categorical blocks reduce to the dual gradients in
\eqref{eq.prop-chain-rule} without explicitly forming $\mathcal F_{x,z}$.

\begin{theorem}\label{thm.NGD-update}
At inner iteration $i$, define
\begin{equation}\nonumber
\begin{aligned}
\mathcal N_{t,i}^k(x)&=\mathcal N(x;\hat x_t^k(i),P_t^k(i)),\\
q_{t,i}(x)&=\sum_{k'=1}^N\pi_t^{k'}(i)\mathcal N_{t,i}^{k'}(x),\\
\mathcal U_{t,i}(x)&=\log q_{t,i}(x)-\log\MG{x}{t}{t-1}-\log p(y_t|x).
\end{aligned}
\end{equation}
For every component $k$, let
\begin{equation}\nonumber
\begin{aligned}
b_i^k&=\Exp_{\mathcal N_{t,i}^k}\{\nabla_x\mathcal U_{t,i}(x)\},\\
B_i^k&=\Exp_{\mathcal N_{t,i}^k}\{\nabla_x^2\mathcal U_{t,i}(x)\},\\
c_i^k&=\Exp_{\mathcal N_{t,i}^k}\{\mathcal U_{t,i}(x)\}.
\end{aligned}
\end{equation}
The natural gradient step \eqref{eq.NGD-simplified} is
\begin{equation}\label{eq.NGD-update}
\begin{aligned}
{}[P_t^k(i+1)]^{-1}
&=[P_t^k(i)]^{-1}+\alpha_iB_i^k,\\
\hat{x}_t^k(i+1)&=\hat{x}_t^k(i)-\alpha_iP_t^k(i+1)b_i^k,\\
\log\frac{\pi_t^k(i+1)}{\pi_t^N(i+1)}
&=\log\frac{\pi_t^k(i)}{\pi_t^N(i)}+\alpha_i(c_i^N-c_i^k),
\end{aligned}
\end{equation}
for $k=1,\ldots,N$ in the first two equations and $k=1,\ldots,N-1$ in the
weight equation.  Equivalently, the weights obey the multiplicative rule
\begin{equation}\label{eq:weight-multiplicative}
\pi_t^k(i+1)=\frac{\pi_t^k(i)\exp(-\alpha_ic_i^k)}
{\sum_{k'=1}^N\pi_t^{k'}(i)\exp(-\alpha_ic_i^{k'})},
\quad k=1,\ldots,N.
\end{equation}
\end{theorem}

\begin{proof}
Omit $t$ and evaluate all quantities at iteration $i$.  Since
$J=\Exp_{q_i}\{\mathcal U_i(x)\}$, differentiation with respect to any
mixture parameter $\varphi$ gives
\[
\partial_\varphi J
=\int(\partial_\varphi q_i)\,\mathcal U_i\,\d x
+\int q_i\,\partial_\varphi\log q_i\,\d x.
\]
The second integral is zero because it equals
$\partial_\varphi\int q_i\,\d x$.  Bonnet's and Price's identities
\cite{bonnet1964transformations,price1958useful,opper2009variational} therefore
give
\begin{equation}\label{eq.grad-pi}
\begin{aligned}
\frac{\partial J}{\partial\hat x^k}&=\pi^kb_i^k,&
\frac{\partial J}{\partial P^k}&=\frac{\pi^k}{2}B_i^k,\\
\frac{\partial J}{\partial\pi^k}&=c_i^k-c_i^N,
\end{aligned}
\end{equation}
where $\pi^N=1-\sum_{k<N}\pi^k$.  In the conditional expectation
coordinates $\tau^k=\operatorname{col}(\bar x^k,\svec(\Xi^k))$, with
$\bar x^k=\hat x^k$ and $\Xi^k=P^k+\hat x^k(\hat x^k)^\top$, the chain rule
yields
\[
\frac{\partial J}{\partial\bar x^k}
=\pi^k(b_i^k-B_i^k\hat x^k),\qquad
\frac{\partial J}{\partial\Xi^k}=\frac{\pi^k}{2}B_i^k.
\]
Proposition~\ref{prop.NGD-equivalence} cancels the factors $\pi^k$.  Updating
the natural parameter $-\tfrac12(P^k)^{-1}$ consequently gives
$[P^k(i+1)]^{-1}=[P^k(i)]^{-1}+\alpha_iB_i^k$.  Updating
$(P^k)^{-1}\hat x^k$ and substituting this precision recursion gives
\[
[P^k(i+1)]^{-1}\hat x^k(i+1)
=[P^k(i+1)]^{-1}\hat x^k(i)-\alpha_i b_i^k,
\]
which is the stated mean update.  The dual pair
$(\log(\pi^k/\pi^N),\pi^k)$ together with \eqref{eq.grad-pi} gives the
log-weight-ratio update in \eqref{eq.NGD-update}.  Exponentiating it and
normalizing over $k$ gives \eqref{eq:weight-multiplicative}.
\end{proof}

Compared with the NANO update \cite{cao2024nano}, the function
$\mathcal U_{t,i}$ here additionally contains $\log q_{t,i}$ and
$\log\MG{x}{t}{t-1}$, so the components are coupled with each other during
the iteration.

\begin{remark}\label{rem:stationarity}
By \eqref{eq.grad-pi} and Proposition~\ref{prop.NGD-equivalence}, an interior
point is a stationary point of $J$ if and only if, for all $k$,
\[
\begin{aligned}
\Exp_{\mathcal N_t^k}\{\nabla_x\mathcal U_t\}&=0,\qquad
\Exp_{\mathcal N_t^k}\{\nabla_x^2\mathcal U_t\}=0,\\
\Exp_{\mathcal N_t^k}\{\mathcal U_t\}&=\Exp_{\mathcal N_t^N}\{\mathcal U_t\},
\end{aligned}
\]
where $\mathcal N_t^k=\mathcal N(\hat x_t^k,P_t^k)$ and $\mathcal U_t$ is the
log-ratio between $q$ and the unnormalized posterior
$p(y_t|x)\MG{x}{t}{t-1}$.  When $q$ equals the exact
posterior, $\mathcal U_t$ is a constant and these conditions hold.  When
$N=1$, the first two conditions reduce to the stationary-point equations of
the Gaussian variational update in \cite{cao2024nano}.
\end{remark}

\begin{remark}\label{rem:gsf}
It is interesting to compare \eqref{eq:weight-multiplicative} with the
reweighting rule \eqref{eq:gsf-weight} of GSFs.  If the iteration starts from
the prediction, then
$q_{t,0}=\MG{x}{t}{t-1}$ and $\mathcal U_{t,0}(x)=-\log p(y_t|x)$.  In this case,
the first step with $\alpha_0=1$ gives
\[
\pi_t^k(1)\propto\pi_{t|t-1}^k
\exp\!\big(\Exp_{\mathcal N^k_{t|t-1}}\{\log p(y_t|x)\}\big),
\]
whereas the GSF uses
$\ell_t^k=\Exp_{\mathcal N^k_{t|t-1}}\{p(y_t|x)\}$.  By Jensen's inequality, the
exponential factor above is no larger than $\ell_t^k$.  In the subsequent
iterations, $c_i^k$ is evaluated at the updated components and also contains
$\log q_{t,i}-\log\MG{x}{t}{t-1}$, so the weights are further adjusted as the
components move.  This is different from the GSF, where the weights are
computed only once.
\end{remark}

\begin{remark}\label{rem:kalman}
Consider the linear--Gaussian measurement model with $h(x)=Hx$ and $\zeta_t\sim\mathcal N(0,R)$, and let all predicted
components coincide, $\MG{x}{t}{t-1}=\mathcal N(x;\hat x_{t|t-1},P_{t|t-1})$,
which includes the case $N=1$.  Starting from the prediction with $\alpha_0=1$,
$\mathcal U_{t,0}(x)=\tfrac12(y_t-Hx)^\top R^{-1}(y_t-Hx)$ up to a constant,
and \eqref{eq.NGD-update} gives, for every component,
\[
\begin{aligned}
{}[P_t^k(1)]^{-1}&=P_{t|t-1}^{-1}+H^\top R^{-1}H,\\
\hat x_t^k(1)&=\hat x_{t|t-1}+P_t^k(1)H^\top R^{-1}(y_t-H\hat x_{t|t-1}),
\end{aligned}
\]
with unchanged weights because all $c_0^k$ are equal.  This is the Kalman
update in information form.  The resulting $q_{t,1}$ is the exact posterior,
so $\mathcal U_{t,1}$ is constant and the iterate is a fixed point.
Together with \eqref{eq:moment-matching-additive}, which is exact for linear
$f$, NANO-M reduces to the Kalman filter on linear--Gaussian models.
\end{remark}

\begin{remark}\label{rem:expectations}
The expectations in Theorem~\ref{thm.NGD-update} generally do not admit closed
forms and can be estimated by Monte Carlo sampling.  In particular, define
the responsibility
$r_{t,i}^k(x)=\pi_t^k(i)\mathcal N_{t,i}^k(x)/q_{t,i}(x)$.  Following
\cite{lin2019fast}, samples $x\sim q_{t,i}$ weighted by the importance ratio
$r_{t,i}^k(x)/\pi_t^k(i)=\mathcal N_{t,i}^k(x)/q_{t,i}(x)$ give unbiased
component-expectation estimates, so one sample batch can be reused for all
$N$ components.  Alternatively, the expectations can be computed for each
component by a deterministic rule such as cubature
\cite{arasaratnam2009cubature}, which is used in our experiments.  Note that
$B_i^k$ may be indefinite, in which case the precision recursion in
\eqref{eq.NGD-update} may lose positive definiteness.  Following
\cite{zhang2025nanop}, we use a Gauss--Newton approximation of the Hessian
together with backtracking on $\alpha_i$ to avoid this issue.
\end{remark}

In practice, the joint Fisher metric can be overly aggressive in the weight
block when several components overlap: their latent labels remain distinct in
$q(x,Z)$ even though redistributing their weights barely changes the marginal
$q(x)$.  We therefore use an overlap-aware damping factor.  For $N>1$ with
interior weights, define
\begin{equation}
  \rho_i = \frac{\mathcal I_{q_{t,i}}(Z;X)}{\mathcal H_{q_{t,i}}(Z)} \in [0,1],
  \label{eq:overlap-weight-damping}
\end{equation}
where $\mathcal H_{q_{t,i}}(Z)$ is the entropy of the component label and
$\mathcal I_{q_{t,i}}(Z;X)=\sum_k\pi_t^k(i)\Exp_{\mathcal N_{t,i}^k}
\{\log r_{t,i}^k(x)-\log\pi_t^k(i)\}$.  This normalization is the directional
uncertainty coefficient \cite{theil1970estimation}; its range and limiting
cases follow from standard mutual-information identities
\cite{cover2006elements}.  For $N=1$, we set $\rho_i=1$.  The weight step in
\eqref{eq.NGD-update}, or equivalently the exponent in
\eqref{eq:weight-multiplicative}, is multiplied by $\rho_i$,
while the mean and covariance steps are unchanged.  Thus identical components
give $\rho_i=0$ and do not undergo artificial label-weight motion, whereas
$\mathcal H(Z\mid X)\to0$---equivalently, the component overlap vanishes---gives
$\rho_i\to1$ and recovers the original natural-gradient update.  We estimate
$\mathcal I_{q_{t,i}}(Z;X)$ with the same positive-weight
quadrature rule used for the component expectations.

\subsection{Local Convergence of the Measurement Update}

The original single-Gaussian analysis proves local descent by a Taylor
expansion in the mean and precision coordinates \cite{cao2024nano}.  That
component-wise quadratic argument cannot simply be copied here, because
$\log q(x)$ couples every component and the weights.  We instead use the
positive-definite joint Fisher matrix in \eqref{eq:block-fisher}.  The metric
Hessian bound below is a local Fisher-metric analogue of relative smoothness
\cite{bauschke2017descent,lu2018relatively}.
For a fixed filtering time $t$, suppress $t$, write $\theta_i=\theta_t(i)$,
and let $g_i=\nabla_\theta J(\theta_i)$,
$\mathcal F_i=\mathcal F_{x,z}(\theta_i)$, and
\begin{equation}\nonumber
\mathcal D_i=\operatorname{blkdiag}
(\mathbb I_{d_{\rm G}},\rho_i\mathbb I_{N-1}),
\qquad d_i=-\mathcal D_i\mathcal F_i^{-1}g_i,
\end{equation}
where $d_{\rm G}=N[n+n(n+1)/2]$ is the number of Gaussian coordinates,
$\rho_i\equiv1$ gives the undamped method, and
\eqref{eq:overlap-weight-damping} gives the implemented weight damping.

\begin{assumption}\label{ass:local-convergence}
The likelihood and the predicted density are strictly positive, and $J$ is
twice continuously differentiable on the interior of the parameter domain.
The iterates and the line segments between consecutive iterates lie in a
compact set $\mathcal K$ in that interior; hence there are constants
$\epsilon,\underline p,\overline p>0$ such that $\pi^k(i)\geq\epsilon$ and
$\underline p\,\mathbb I_n\preceq P^k(i)\preceq\overline p\,\mathbb I_n$ for
all $i$ and $k$.  There is a constant $\kappa_{\mathcal K}<\infty$ such that,
for every $i$, every $\theta$ on the segment between $\theta_i$ and
$\theta_{i+1}$, and every vector $\Delta\theta$,
\begin{equation}\label{eq:fisher-smoothness}
(\Delta\theta)^\top\nabla^2J(\theta)\Delta\theta
\leq\kappa_{\mathcal K}(\Delta\theta)^\top\mathcal F_i\Delta\theta.
\end{equation}
The expectations are exact, and the step sizes satisfy
$0<\underline\alpha\leq\alpha_i\leq1/\kappa_{\mathcal K}$.
\end{assumption}

\begin{theorem}\label{thm:ngd-convergence}
Under Assumption~\ref{ass:local-convergence}, the damped update
$\theta_{i+1}=\theta_i+\alpha_i d_i$ satisfies, with
$J_\star\triangleq\min_{\theta\in\mathcal K}J(\theta)$,
\begin{equation}\label{eq:ngd-sufficient-decrease}
J(\theta_{i+1})\leq J(\theta_i)
-\frac{\alpha_i}{2}\,
g_i^\top\mathcal D_i\mathcal F_i^{-1}g_i.
\end{equation}
Consequently, $J(\theta_i)$ converges and
\begin{equation}\label{eq:ngd-scaled-stationarity}
\sum_{i=0}^{\infty}\alpha_i\,
g_i^\top\mathcal D_i\mathcal F_i^{-1}g_i<\infty.
\end{equation}
Moreover, the following statements hold.
\begin{enumerate}[leftmargin=*,label=(\roman*)]
\item For the undamped method and for the overlap factor
\eqref{eq:overlap-weight-damping}, every accumulation point of
$\{\theta_i\}$ is a stationary point of the MOG update objective $J$.
\item If $\rho_i\geq\underline\rho>0$ for all $i$, with $\underline\rho=1$
for the undamped method, then
\begin{equation}\label{eq:ngd-sublinear-rate}
\min_{0\leq i<T}g_i^\top\mathcal F_i^{-1}g_i
\leq\frac{2[J(\theta_0)-J_\star]}
{\underline\alpha\,\underline\rho\,T}.
\end{equation}
\item If, in addition, $J$ satisfies on $\mathcal K$ the Fisher-metric
analogue of the Polyak--\L{}ojasiewicz condition
\cite{polyak1963gradient,karimi2016linear},
$\tfrac12\nabla J(\theta)^\top\mathcal F_{x,z}(\theta)^{-1}\nabla J(\theta)
\geq\nu_{\rm PL}[J(\theta)-J_\star]$ for some $\nu_{\rm PL}>0$, then
\begin{equation}\label{eq:ngd-linear-rate}
J(\theta_i)-J_\star
\leq(1-\underline\alpha\,\underline\rho\,\nu_{\rm PL})^i\,
[J(\theta_0)-J_\star].
\end{equation}
\end{enumerate}
\end{theorem}

\begin{proof}
Let
$p_t^\star(x)\propto p(y_t\mid x)\MG{x}{t}{t-1}$ be the normalized Bayesian
update of the predicted prior.  Then
$J(\theta)=\KL(q_\theta\|p_t^\star)+C_t$ for a constant $C_t$, so $J$ is
bounded below.  Define
$\mathcal V_i=g_i^\top\mathcal D_i\mathcal F_i^{-1}g_i$.  Because
$\mathcal F_i$ is block diagonal with the block partition of $\mathcal D_i$,
the two matrices commute, and $0\preceq\mathcal D_i\preceq\mathbb I$ gives
\begin{equation}\label{eq:direction-identities}
g_i^\top d_i=-\mathcal V_i,\qquad
d_i^\top\mathcal F_i d_i
=g_i^\top\mathcal D_i^2\mathcal F_i^{-1}g_i\leq\mathcal V_i.
\end{equation}
Taylor's formula along the segment from $\theta_i$ to $\theta_{i+1}$,
followed by \eqref{eq:fisher-smoothness}, \eqref{eq:direction-identities},
and $\alpha_i\leq1/\kappa_{\mathcal K}$, gives
\[
J(\theta_{i+1})
\leq J(\theta_i)-\alpha_i\mathcal V_i
+\frac{\kappa_{\mathcal K}\alpha_i^2}{2}\mathcal V_i
\leq J(\theta_i)-\frac{\alpha_i}{2}\mathcal V_i,
\]
which is \eqref{eq:ngd-sufficient-decrease}.  Summing this inequality and
using the lower bound on $J$ proves \eqref{eq:ngd-scaled-stationarity}, and
$\alpha_i\geq\underline\alpha$ then gives $\mathcal V_i\to0$.

(i) By compactness and continuity, the eigenvalues of
$\mathcal F_{x,z}(\theta)$ are bounded and bounded away from zero on
$\mathcal K$.  Hence $\mathcal V_i\to0$ forces the Gaussian blocks of $g_i$ to
vanish and $\rho_i\|\nabla_\lambda J(\theta_i)\|^2\to0$.  Let
$\theta_\star\in\mathcal K$ be an accumulation point.  By continuity, the
Gaussian blocks of $\nabla J(\theta_\star)$ are zero.  For the undamped
method, $\nabla_\lambda J(\theta_\star)=0$ as well.  For the overlap factor,
$\rho$ is a continuous function of $\theta$ on $\mathcal K$.  If
$\rho(\theta_\star)>0$, then $\rho_i$ is bounded away from zero along the
convergent subsequence and again $\nabla_\lambda J(\theta_\star)=0$.  If
$\rho(\theta_\star)=0$, then $\mathcal I(Z;X)=0$ at $\theta_\star$, so $Z$
and $X$ are independent and all conditional Gaussians coincide.  Their
$c^k$ are then equal, and \eqref{eq.grad-pi} gives
$\nabla_{\bar\pi}J(\theta_\star)=0$, hence
$\nabla_\lambda J(\theta_\star)=G^\pi\nabla_{\bar\pi}J(\theta_\star)=0$.

(ii) If $\rho_i\geq\underline\rho$, then
$\mathcal D_i\succeq\underline\rho\,\mathbb I$ and
$\mathcal V_i\geq\underline\rho\,g_i^\top\mathcal F_i^{-1}g_i$.  Averaging
the summed inequality over $i<T$ proves \eqref{eq:ngd-sublinear-rate}.

(iii) The gradient domination inequality and
\eqref{eq:ngd-sufficient-decrease} imply
\[
J(\theta_{i+1})-J_\star
\leq(1-\alpha_i\underline\rho\,\nu_{\rm PL})
[J(\theta_i)-J_\star],
\]
and $\alpha_i\geq\underline\alpha$ applied recursively proves
\eqref{eq:ngd-linear-rate}.
\end{proof}

For arbitrary
block damping that may vanish, \eqref{eq:ngd-sufficient-decrease} and
\eqref{eq:ngd-scaled-stationarity} guarantee only scaled stationarity.  For
the specific overlap factor \eqref{eq:overlap-weight-damping}, however, every
accumulation point is still stationary: $\rho=0$ implies that all
positive-weight conditional components coincide, in which case weight
redistribution leaves the marginal $q(x)$ unchanged.  The full-norm rate
\eqref{eq:ngd-sublinear-rate} still requires a positive lower bound.  The result is
local and concerns the inner optimization at a fixed filtering time: because
the MOG objective is nonconvex and invariant to label permutations, it does
not claim global convergence or cross-time estimation-error stability.
A halving backtracking safeguard can enforce feasibility and the local
step-size bound \cite{armijo1966minimization}.  The theorem is stated for exact
expectations; deterministic
quadrature or Monte Carlo directions require the corresponding standard
inexact- or stochastic-gradient conditions.

\subsection{Algorithm and Computational Complexity}\label{sec:algorithm}

Algorithm~\ref{alg:nano-m} summarizes one filtering step of NANO-M.  In the
update step, the iteration is initialized at the predicted mixture by
default, and other initial points, such as the output of a GSF update, can
also be used as a warm start.  Note that with Gaussian process noise the
prediction maps $N$ components to $N$ components, so the number of
components stays fixed and no mixture reduction is needed.

\begin{algorithm}[!t]
\caption{NANO-M: one filtering step}\label{alg:nano-m}
\begin{algorithmic}[1]
\Require $\{\pi_{t-1|t-1}^k,\hat x_{t-1|t-1}^k,P_{t-1|t-1}^k\}_{k=1}^N$,
$y_t$, step sizes $\{\alpha_i\}$, iteration budget $I$
\Statex \textbf{Prediction} (Corollaries~\ref{cor:pi-opt-Ll}
and~\ref{cor:moment-matching})
\For{$k=1,\ldots,N$}
  \State $\pi_{t|t-1}^k\gets\pi_{t-1|t-1}^k$
  \State $\hat x_{t|t-1}^k\gets
  \Exp_{\mathcal N^k_{t-1|t-1}}\{f(x)\}$
  \State $P_{t|t-1}^k\gets
  \Cov_{\mathcal N^k_{t-1|t-1}}\{f(x)\}+Q$
\EndFor
\Statex \textbf{Update} (Theorem~\ref{thm.NGD-update})
\State $(\pi_t(0),\hat x_t(0),P_t(0))\gets
(\pi_{t|t-1},\hat x_{t|t-1},P_{t|t-1})$
\For{$i=0,\ldots,I-1$}
  \State Evaluate $b_i^k$, $B_i^k$, $c_i^k$ for all $k$, and $\rho_i$ by
  \eqref{eq:overlap-weight-damping}
  \For{$k=1,\ldots,N$}
    \State $[P_t^k(i+1)]^{-1}\gets[P_t^k(i)]^{-1}+\alpha_iB_i^k$
    \State $\hat x_t^k(i+1)\gets\hat x_t^k(i)-\alpha_iP_t^k(i+1)b_i^k$
    \State $\tilde\pi^k\gets\pi_t^k(i)\exp(-\alpha_i\rho_ic_i^k)$
  \EndFor
  \State $\pi_t^k(i+1)\gets\tilde\pi^k/\sum_{k'}\tilde\pi^{k'}$ for all $k$
  \State If some $P_t^k(i+1)\not\succ0$ or $J$ increases, halve
  $\alpha_i$ and repeat the step
\EndFor
\State $(\pi_{t|t},\hat x_{t|t},P_{t|t})\gets(\pi_t(I),\hat x_t(I),P_t(I))$
\State \Return $\{\pi_{t|t}^k,\hat x_{t|t}^k,P_{t|t}^k\}_{k=1}^N$ and
$\hat x_{t|t}=\sum_{k}\pi_{t|t}^k\hat x_{t|t}^k$
\end{algorithmic}
\end{algorithm}

We then analyze the computational cost.  Let $S$ denote the number of
quadrature nodes per component ($S=2n$ for the third-degree cubature rule),
and let $C_f$ and $C_h$ denote the costs of evaluating the transition model
and the likelihood at one node.  The prediction step costs
$\mathcal O(N(SC_f+n^3))$, which is the same as a sigma-point GSF.  In each
update iteration, we need to evaluate the likelihood and two $N$-component
mixture log-densities, together with their gradients and Hessians, at $NS$
nodes.  Each mixture evaluation costs $\mathcal O(Nn^2)$ once the component
precisions are factorized.  Therefore, one iteration costs
$\mathcal O(NS(C_h+Nn^2)+Nn^3)$, i.e., $\mathcal O(N^2n^3+NnC_h)$ for the
cubature rule.  As a comparison, a sigma-point GSF update costs
$\mathcal O(N(n^3+nC_h))$ when the measurement dimension is of the order of
$n$.  The extra factor $N$ comes from the coupling between components through
$\log q_{t,i}$ and $\log\MG{x}{t}{t-1}$, and the total update cost grows
linearly with the number of iterations $I$.

\section{Discussions}\label{sec:discussion}

\textbf{Gaussian Sum Filters.}  The idea of approximating the filtering
posterior by a mixture of Gaussians dates back to the Gaussian sum filter
\cite{sorenson1971recursive,alspach1972nonlinear}.  Later works replace the
EKF used for each component with the UKF or other sigma-point filters
\cite{luo2010scaled}, represent each component by particles
\cite{kotecha2003gaussian}, or adapt the weights during propagation
\cite{terejanu2011adaptive}.  Mixtures also appear in multiple hypothesis
tracking \cite{reid1979algorithm} and the interacting multiple model
estimator \cite{blom1988interacting}, where the components correspond to
discrete data association or mode hypotheses, and mixture reduction is
usually needed to keep the number of components bounded
\cite{runnalls2007reduction}.  A common feature of these methods is that each
component is updated by a Kalman-type rule and its weight is then rescaled by
an approximate likelihood.  In contrast, NANO-M derives the updates of all
mixture parameters from a single variational objective.  Our analysis also
provides an interpretation of the propagation step used in GSFs.  By
Corollaries~\ref{cor:pi-opt-Ll} and~\ref{cor:moment-matching}, keeping the
weights and propagating each component separately is optimal for the
surrogate $L_{\mathrm{lb}}$, and Proposition~\ref{prop:prediction-upper}
bounds the loss caused by using this surrogate.  The difference between our
weight update and the likelihood reweighting of GSFs is discussed in
Remark~\ref{rem:gsf}.

\textbf{Gradient-Based Gaussian Filters.}  Many Gaussian filters can be
interpreted from an optimization perspective.  For example, the iterated EKF
is equivalent to a Gauss--Newton method \cite{bell1993iterated}, and the
posterior linearization filter iteratively performs statistical linear
regression with respect to the posterior \cite{garcia2015posterior}.  Some
filters directly minimize the KL divergence or other divergences between a
Gaussian and the posterior
\cite{gultekin2017nonlinear,hu2022iterative,guo2023recursive}.  Natural
gradient descent has also been connected with Kalman filtering
\cite{YannOllivier} and used in variational Gaussian filters
\cite{yumei2022variational,lambert2022recursive}, and Gaussian variational
inference has been applied to batch state estimation
\cite{barfoot2020exactly}.  The NANO filter and its extensions
\cite{cao2024nano,zhang2025nanop,zhang2025nanolie,liu2026geometryaware} also
belong to this category.  All these methods approximate the posterior by a
single Gaussian.  NANO-M reduces to the NANO filter when $N=1$ and to the
Kalman filter for linear--Gaussian systems (Remark~\ref{rem:kalman}).  When
$N>1$, however, the mixture projection in prediction is no longer tractable,
the weights are constrained to the probability simplex, and the Fisher
information of the mixture can be singular, which are the main issues
addressed in this paper.

\textbf{Natural Gradient Variational Inference with Mixtures.}  In the
machine learning community, natural gradient descent is widely used for
variational inference with exponential-family approximations
\cite{amari1998natural,khan2017conjugate,khan2023bayesian,blei2017variational}.
To handle mixture approximations, Lin \emph{et al.}\ \cite{lin2019fast}
consider the joint distribution of the variable and the component label, and
Arenz \emph{et al.}\ \cite{arenz2018efficient,arenz2023unified} derive
component-wise updates from a variational lower bound with trust regions.
Other mixture-based methods include nonparametric variational inference with
equal-weight isotropic components \cite{gershman2012nonparametric} and
Wasserstein gradient flows \cite{lambert2022variational}.  These methods are
designed for a fixed target distribution.  Our update step adopts the joint
geometry of \cite{lin2019fast}, and for a fixed target the recursions in
Theorem~\ref{thm.NGD-update} have the same form as those in
\cite{lin2019fast}.  However, the filtering problem is different from static
inference in several aspects.  The target distribution changes at every time
step, and the prior is itself a mixture that needs to be propagated through
the nonlinear dynamics.  The corresponding prediction surrogate and its gap
bound are not considered in static variational inference.  In addition, a
filter can only afford a few iterations in each update, and the components
usually overlap after prediction, which motivates the overlap-aware damping
in \eqref{eq:overlap-weight-damping}.  Finally,
Theorem~\ref{thm:ngd-convergence} provides convergence guarantees for the
damped iteration without convexity, including the case where the damping
factor vanishes.

\section{Experiments}\label{sec:experiments}

We evaluate NANO-M on four models of increasing difficulty.  Following the
presentation in \cite{cao2024nano}, each subsection first specifies the model,
then states the property being tested and the resulting conclusion.  All
tabulated results use seed zero, 200 paired trajectories, and 200 filtering
steps; competing filters receive the same truth, controls, and measurements.
We report full-state RMSE and posterior NLL per state dimension, where NLL
is the negative log-likelihood of the true state under the filtering
posterior.  The
four-mode benchmark compares four-component GSFs with NANO-M ($N=1,4$), while
the remaining mixture comparisons use $N=8$.  Table~\ref{tab:main_results} summarizes the main results.

All NANO-M variants use cubature \cite{arasaratnam2009cubature}, a Gauss--Newton Hessian, overlap-aware weight
damping, and objective backtracking for nonlinear models.  These benchmarks
use three inner iterations, a GSF warm start, and fixed benchmark-specific
learning and splitting parameters; complete settings are provided in the
reproducible configuration.  The linear model instead uses one unit step and
coincident components to test exact reduction to the Kalman recursion.

\begin{figure*}[!t]
  \centering
  \subfloat[$t=1$]{%
    \includegraphics[width=0.262\textwidth]{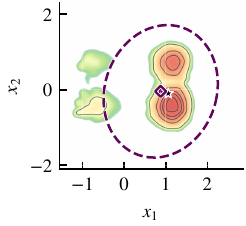}}
  \hfil
  \subfloat[$t=2$]{%
    \includegraphics[width=0.262\textwidth]{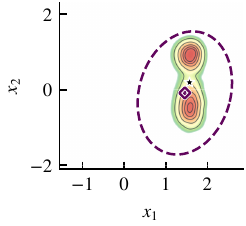}}
  \hfil
  \subfloat[$t=3$]{%
    \includegraphics[width=0.262\textwidth]{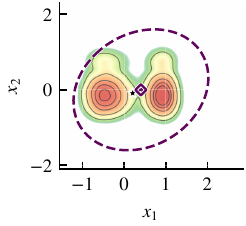}}
  \\[0.6ex]
  \figuregroupdash\\[0.2ex]
  \subfloat[$t=1$]{%
    \includegraphics[width=0.262\textwidth]{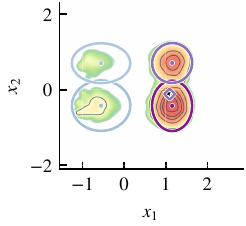}}
  \hfil
  \subfloat[$t=2$]{%
    \includegraphics[width=0.262\textwidth]{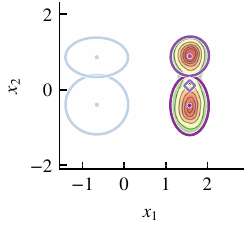}}
  \hfil
  \subfloat[$t=3$]{%
    \includegraphics[width=0.262\textwidth]{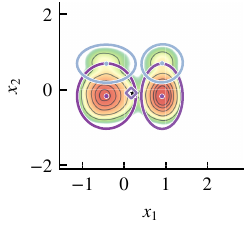}}
  \\[0.2ex]
  \includegraphics[width=0.85\textwidth]{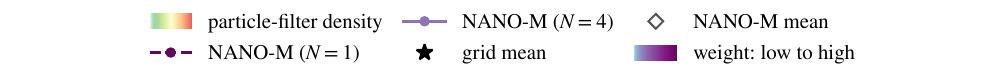}
  \caption{Posterior approximations over three updates for $N=1$ (top) and
  $N=4$ (bottom).  Color denotes the particle-filter density; ellipses show
  Gaussian components, and markers show the grid and NANO-M means.}
  \label{fig:four_mode_noise}
\end{figure*}

\begin{table}[!t]
  \centering
  \caption{Full-state RMSE and NLL per dimension over 200 paired trials.
  Lower is better; bold marks the best mean.}
  \label{tab:main_results}
  \footnotesize
  \setlength{\tabcolsep}{2.5pt}
  \begin{tabular}{@{}llrr@{}}
    \toprule
    Experiment & Method & RMSE & NLL/dim. \\
    \midrule
    Linear Gaussian
      & GSF-EKF ($N=8$) & \textbf{0.1062} & \textbf{-1.09} \\
      & GSF-UKF ($N=8$) & \textbf{0.1062} & \textbf{-1.09} \\
      & NANO-M ($N=1$) & \textbf{0.1062} & \textbf{-1.09} \\
      & NANO-M ($N=8$) & \textbf{0.1062} & \textbf{-1.09} \\
    \midrule
    Four-mode
      & GSF-EKF ($N=4$) & 0.7327 & 31.76 \\
      & GSF-UKF ($N=4$) & 0.8714 & 0.81 \\
      & NANO-M ($N=1$) & 0.5775 & 4.87 \\
      & NANO-M ($N=4$) & \textbf{0.5745} & \textbf{0.01} \\
    \midrule
    Humanoid localization
      & GSF-EKF ($N=8$) & 0.0315 & -3.01 \\
      & GSF-UKF ($N=8$) & 0.0346 & -3.08 \\
      & NANO-M ($N=1$) & 0.0544 & 41.84 \\
      & NANO-M ($N=8$) & \textbf{0.0280} & \textbf{-3.12} \\
    \midrule
    Humanoid contact
      & GSF-EKF ($N=8$) & 0.0317 & -2.85 \\
      & GSF-UKF ($N=8$) & 0.0287 & -3.08 \\
      & NANO-M ($N=1$) & 0.0315 & -2.73 \\
      & NANO-M ($N=8$) & \textbf{0.0275} & \textbf{-3.09} \\
    \bottomrule
  \end{tabular}
\end{table}

\subsection{Linear--Gaussian Exactness}

The first model is a one-dimensional constant-velocity tracker,
\begin{equation}\nonumber
\begin{aligned}
x_t&=\begin{bmatrix}1&0.1\\0&1\end{bmatrix}x_{t-1}
+\begin{bmatrix}0.005\\0.1\end{bmatrix}u_t+\xi_t,\\
y_t&=\begin{bmatrix}1&0\end{bmatrix}x_t+\zeta_t.
\end{aligned}
\end{equation}
Here $u_t=0.15\sin(t/25)$,
$P_0=\operatorname{diag}(1,0.25)$,
$Q=\operatorname{diag}(0.02^2,0.05^2)$, and $R=0.1^2$; all mixture components
start identically.  This experiment tests whether NANO-M reduces to the exact
Kalman recursion, as stated in Remark~\ref{rem:kalman}, rather than seeking
a multimodal advantage.  All methods give
RMSE $0.1062$ and NLL $-1.09$.  Across 40,000 saved posteriors, the largest
NANO-M ($N=1$) discrepancy from the Kalman solution is
$1.9\times10^{-14}$ in the mean and $3.9\times10^{-16}$ in the covariance,
numerically verifying the derived update.

\subsection{Nonlinear Four-Mode-Noise Benchmark}
\begin{figure*}[!t]
  \centering
  \subfloat[$i=0$]{%
    \includegraphics[width=0.223\textwidth]{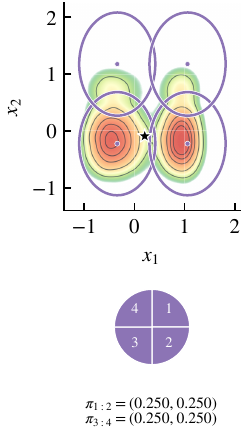}}
  \hfil
  \subfloat[$i=2$]{%
    \includegraphics[width=0.223\textwidth]{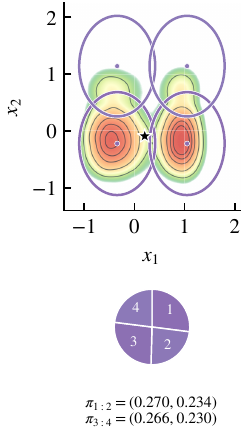}}
  \hfil
  \subfloat[$i=10$]{%
    \includegraphics[width=0.223\textwidth]{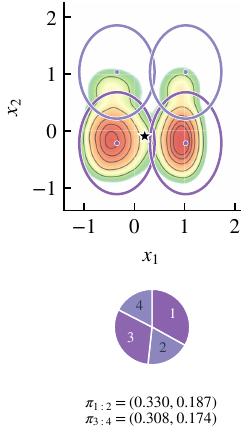}}
  \hfil
  \subfloat[$i=40$]{%
    \includegraphics[width=0.223\textwidth]{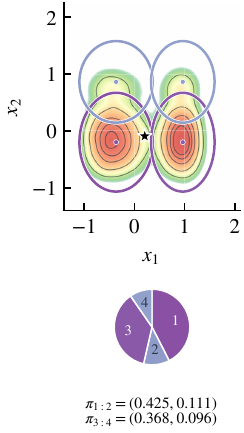}}
  \\[0.2ex]
  \includegraphics[width=0.85\textwidth]{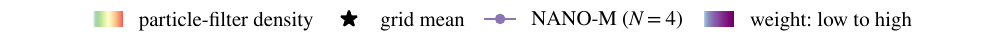}
  \caption{NANO-M ($N=4$) convergence at $t=3$ from the prediction at $i=0$.
  Panels show the posterior approximation and component weights.}
  \label{fig:four_mode_iteration}
\end{figure*}

The second model combines a four-branch planar disturbance with a nonlinear
growth coordinate, $x_t=[p_t^\top,w_t]^\top\in\mathbb R^3$ with
$p_t=[p_{1,t},p_{2,t}]^\top$:
\begin{equation}\nonumber
\begin{aligned}
p_t&=0.25p_{t-1}+u_t^p+\xi_t^p,\\
w_t&=0.5w_{t-1}+\frac{15w_{t-1}}{1+100w_{t-1}^2}+u_t^w+\xi_t^w,\\
y_t&=[p_{1,t}^2,p_{2,t}^2,5w_t^2]^\top+\zeta_t.
\end{aligned}
\end{equation}
The process noise $\xi_t=[(\xi_t^p)^\top,\xi_t^w]^\top$ is an equally
weighted four-component mixture, and the measurement noise and the initial
state are Gaussian:
\begin{equation}\nonumber
\begin{aligned}
\xi_t&\sim\frac14\sum_{s\in\{-1,1\}^2}
\mathcal N\big([0.7s^\top,0]^\top,\,0.1^2\,\mathbb I_3\big),\\
\zeta_t&\sim\mathcal N\big(0,\operatorname{diag}(0.05^2,0.05^2,0.60^2)\big),\\
x_0&\sim\mathcal N\big(0,\operatorname{diag}(0.1^2,0.1^2,0.05)\big).
\end{aligned}
\end{equation}
The known inputs are $u_t^p=0.1[\cos(0.55t),\sin(0.55t)]^\top$ and
$u_t^w=0.8\cos(1.2(t-1))$.  The squared observation preserves four planar
sign hypotheses, while the rational map adds strong transition nonlinearity.
Mixture prediction forms the exact noise convolution and then applies
deterministic moment-preserving reduction.

This benchmark tests whether multiple optimized components improve the full
posterior rather than only its mean.  Formal statistics use the common
200-trajectory protocol.  For the visual diagnosis in
Figs.~\ref{fig:four_mode_noise}--\ref{fig:four_mode_iteration}, a separate
trajectory uses broader planar noise and a stronger known input so that all
four branches remain visible.  An independent 120,000-particle filter supplies
the density reference, and a factorized grid recursion supplies the planar
posterior mean.  These display-only settings do not alter the formal Monte
Carlo results.

Figure~\ref{fig:four_mode_noise} tests this representational claim directly.
The particle posterior retains four sign-compatible basins: $N=1$ forms a
central compromise, whereas $N=4$ follows all four branches.  Relative to the
independent grid mean, their errors at $t=1,2,3$ are
$(0.190,0.301,0.216)$ and $(0.038,0.084,0.034)$, respectively.  The corresponding
true-state NLL ranges are $[-0.05,1.88]$ and $[-0.79,0.68]$.  Thus four components
improve both the posterior density and its conditional mean.

Figure~\ref{fig:four_mode_iteration} further verifies that this result is
produced by the natural-gradient update.  Starting directly from the
prediction at $t=3$ with a smaller display-only step size, the objective
decreases monotonically as the components contract toward the four particle
modes and their initially uniform weights adapt to the observation.  The
formal statistics retain the settings stated above.

On the formal trials, NANO-M ($N=4$) gives the lowest RMSE ($0.5745$) and NLL
($0.01$).  Its similar RMSE to $N=1$ but much lower NLL ($4.87$ for $N=1$)
confirms that four components are needed to represent the posterior.  In comparison, the two GSFs with the same number of components have larger
RMSE, and GSF-EKF also has a much larger NLL.

\begin{figure}[!t]
  \centering
  \subfloat[Horizontal position.\label{fig:contact_horizontal_rmse}]{%
    \includegraphics[width=0.98\linewidth]{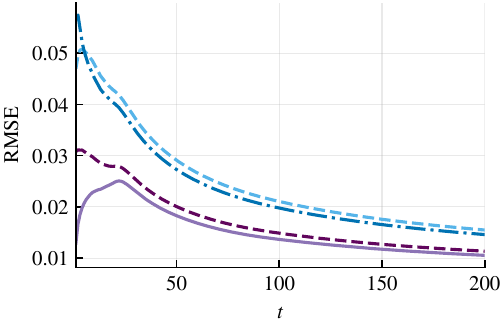}}
  \\[0.2ex]
  \subfloat[Yaw.\label{fig:contact_yaw_rmse}]{%
    \includegraphics[width=0.98\linewidth]{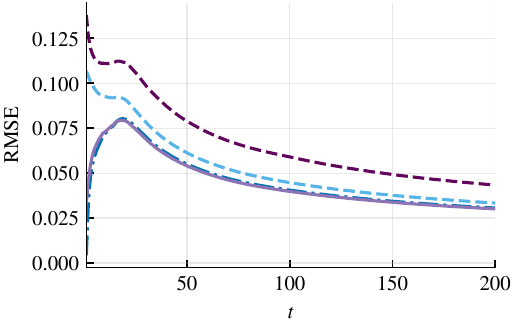}}
  \\[0.2ex]
  \includegraphics[width=0.98\linewidth]{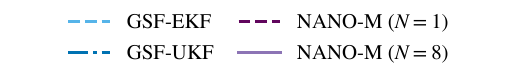}
  \caption{Cumulative RMSE for horizontal position and yaw.  NANO-M ($N=8$)
  gives the lowest horizontal error, while $N=1$ accumulates yaw error.}
  \label{fig:contact_component_rmse}
\end{figure}

\begin{figure}[!t]
  \centering
  \subfloat[$N=1$, $i=0$\label{fig:contact_nano_prediction}]{%
    \includegraphics[width=0.47\linewidth]{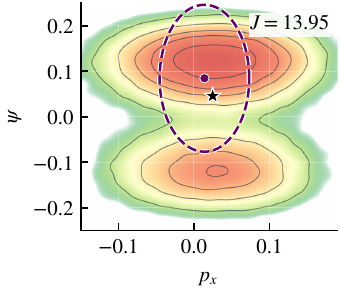}}
  \hfil
  \subfloat[$N=2$, $i=0$\label{fig:contact_prediction}]{%
    \includegraphics[width=0.47\linewidth]{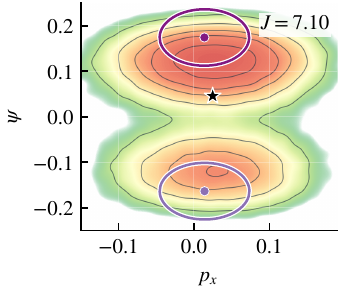}}
  \\[0.2ex]
  \subfloat[$N=1$, $i=2$\label{fig:contact_nano_iter_two}]{%
    \includegraphics[width=0.47\linewidth]{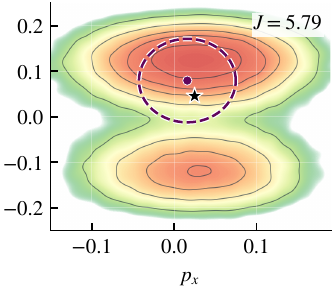}}
  \hfil
  \subfloat[$N=2$, $i=2$\label{fig:contact_iter_two}]{%
    \includegraphics[width=0.47\linewidth]{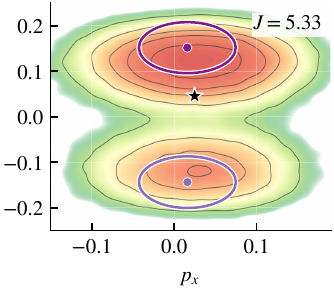}}
  \\[0.2ex]
  \subfloat[$N=1$, $i=10$\label{fig:contact_nano_iter_ten}]{%
    \includegraphics[width=0.47\linewidth]{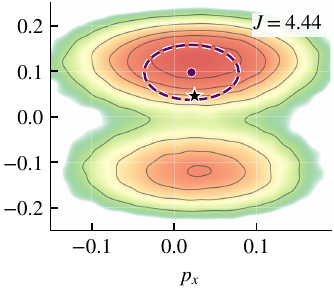}}
  \hfil
  \subfloat[$N=2$, $i=10$\label{fig:contact_iter_ten}]{%
    \includegraphics[width=0.47\linewidth]{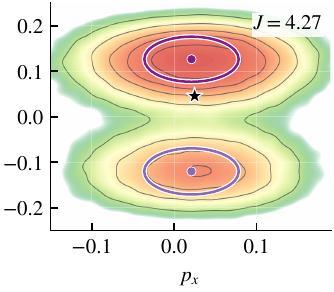}}
  \\[0.2ex]
  \includegraphics[width=0.98\linewidth]{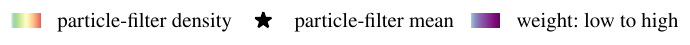}
  \caption{Fixed-target convergence at $t=1$ for $N=1$ (left) and $N=2$
  (right).  The three rows show $i=0,2,10$ relative to the reference
  density.}
  \label{fig:contact_iteration_convergence}
\end{figure}

\subsection{Policy-Driven Humanoid Localization}

The third model localizes a floating-base humanoid (Unitree G1) with state
$x_t=[p_t^\top,v_t^\top,\gamma_t^\top]^\top\in\mathbb R^9$, where $p_t$ and
$v_t$ are the base position and velocity and
$\gamma_t=(\phi_t,\vartheta_t,\psi_t)^\top$ collects the ZYX roll, pitch, and
yaw angles.  The standard IMU propagation \cite{forster2017onmanifold} is
\begin{equation}\label{eq:g1-system}
\begin{aligned}
a_t&=C_{\rm WB}(\gamma_{t-1})a_t^{\rm imu}+g,\\
p_t&=p_{t-1}+\Delta t\, v_{t-1}+\tfrac12\Delta t^2a_t+\xi_t^p,\\
v_t&=v_{t-1}+\Delta t\, a_t+\xi_t^v,\\
\gamma_t&=A_\gamma\gamma_{t-1}+\Delta t\, E(\gamma_{t-1})\omega_t+\xi_t^\gamma,
\end{aligned}
\end{equation}
where $a_t^{\rm imu}$ and $\omega_t$ are the measured specific force and
angular rate, $C_{\rm WB}$ and $E$ are the standard body-to-world rotation
and Euler-rate maps, $\Delta t=0.02$~s, $g=(0,0,-9.81)^\top$, and
$A_\gamma=\operatorname{diag}(1,1,0.99)$.  The observation is
\begin{equation}\nonumber
\begin{aligned}
y_t=[&r_{1,t},r_{2,t},p_{z,t},\phi_t,\vartheta_t,\cos(2\psi_t),\\
&s_x(p_{x,t})p_{y,t},s_x(p_{x,t})\sin\psi_t]^\top+\zeta_t,
\end{aligned}
\end{equation}
where $r_{j,t}=\|p_t-b_j\|$ is the range to anchor $b_j$, with
$b_1=(-1,0,0.8)^\top$ and $b_2=(3,0,0.8)^\top$
\cite{gezici2005localization}, and
$s_x(u)=0.01+0.99/[1+\exp(-(u-0.40)/0.06)]$ is a smooth gate.  The two
ranges and the axial compass $\cos(2\psi_t)$ are invariant to the reflection
$(p_y,\psi)\mapsto(-p_y,-\psi)$, and the gate reveals the signed features
only after the robot has moved forward.

The input is a fixed 200-step sequence generated by a nominal G1 walking
policy \cite{unitree2025rlgym}, with a $0.38\,\mathrm{rad/s}$ yaw-rate
increment after $t=70$.  The nominal trajectory sets the initial mean, and
the initial, process, and measurement covariances are diagonal.  Their
complete numerical values are provided in the reproducible configuration.

This benchmark tests whether a mixture can preserve the reflected lateral
position and yaw hypotheses supported by the ranges and axial compass until
the signed features become visible.  The trajectory is fully observable
(rank nine), and the base height remains in $[0.63,0.88]$ m.  NANO-M ($N=8$)
achieves RMSE $0.0280$, compared with $0.0315$ for the best GSF and $0.0544$ for
$N=1$, showing that retaining the temporary hypotheses improves the final
state estimate.  It also gives the lowest NLL, $-3.12$.

\begin{figure*}[!t]
  \centering
  \subfloat[$N=1$, $t=2$ (prediction)]{%
    \includegraphics[width=0.235\textwidth]{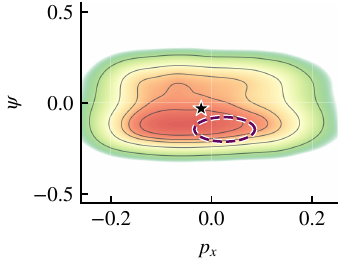}}
  \hfil
  \subfloat[$N=1$, $t=2$ (update)]{%
    \includegraphics[width=0.235\textwidth]{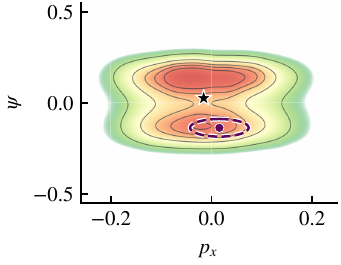}}
  \hfil
  \subfloat[$N=2$, $t=2$ (prediction)]{%
    \includegraphics[width=0.235\textwidth]{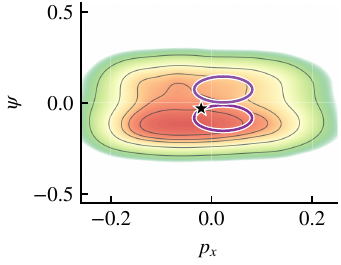}}
  \hfil
  \subfloat[$N=2$, $t=2$ (update)]{%
    \includegraphics[width=0.235\textwidth]{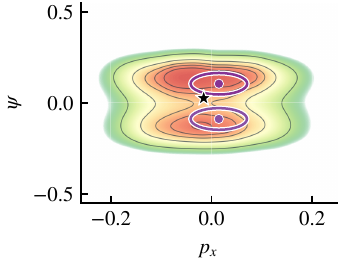}}
  \\[-0.2ex]
  \subfloat[$N=1$, $t=4$ (prediction)]{%
    \includegraphics[width=0.235\textwidth]{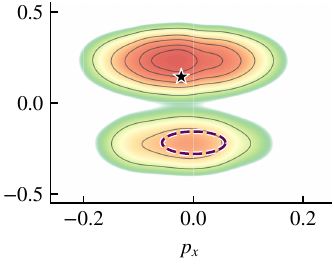}}
  \hfil
  \subfloat[$N=1$, $t=4$ (update)]{%
    \includegraphics[width=0.235\textwidth]{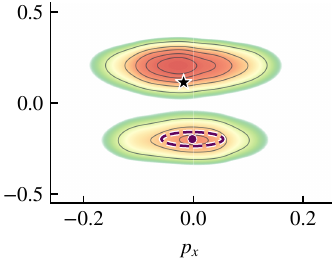}}
  \hfil
  \subfloat[$N=2$, $t=4$ (prediction)]{%
    \includegraphics[width=0.235\textwidth]{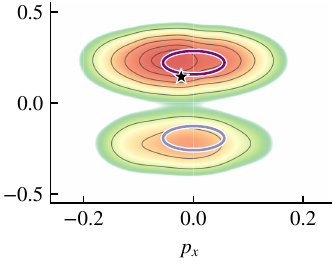}}
  \hfil
  \subfloat[$N=2$, $t=4$ (update)]{%
    \includegraphics[width=0.235\textwidth]{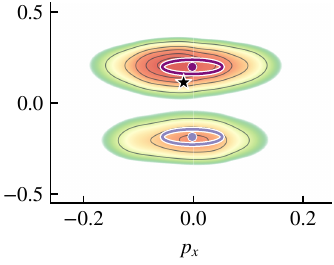}}
  \\[-0.2ex]
  \subfloat[$N=1$, $t=6$ (prediction)]{%
    \includegraphics[width=0.235\textwidth]{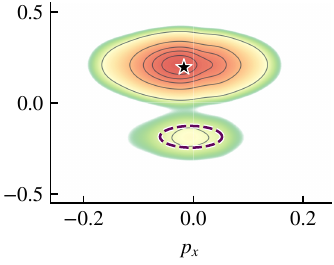}}
  \hfil
  \subfloat[$N=1$, $t=6$ (update)]{%
    \includegraphics[width=0.235\textwidth]{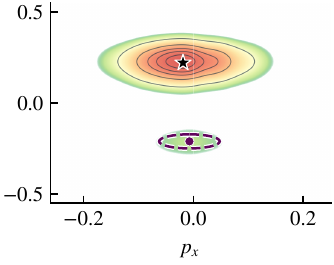}}
  \hfil
  \subfloat[$N=2$, $t=6$ (prediction)]{%
    \includegraphics[width=0.235\textwidth]{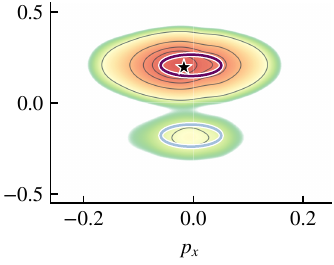}}
  \hfil
  \subfloat[$N=2$, $t=6$ (update)]{%
    \includegraphics[width=0.235\textwidth]{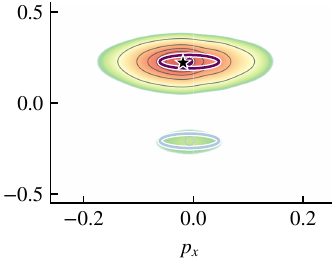}}
  \\[0.2ex]
  \includegraphics[width=0.62\textwidth]{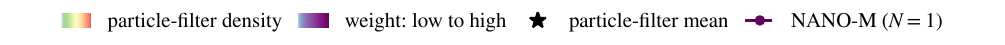}\\[-0.2ex]
  \includegraphics[width=0.62\textwidth]{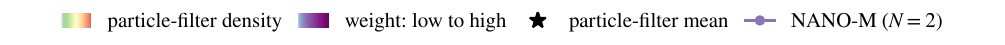}
  \caption{Recursive prediction and update of NANO-M with $N=1$ (left two
  columns) and $N=2$ (right two columns) on the same run at three filtering
  times.  The single Gaussian selects the lower branch, after which its
  predictions no longer support the upper particle-filtering branch.  With
  $N=2$, both branches survive prediction, allowing later measurements to
  reweight the components and select the upper particle-filtering branch.}
  \label{fig:contact_recursive}
\end{figure*}

\subsection{Humanoid Contact Estimation}

The final model represents contact-aided state estimation for a floating-base
humanoid performing a squat into double support
\cite{bloesch2012state,rotella2014state,hartley2020contact}.  It uses the same
state and inertial dynamics as~\eqref{eq:g1-system}, with the additional
stabilizing acceleration
$a^{\rm fb}=(-4p_x-2v_x,-4p_y-2v_y,-8(p_z-0.75)-3v_z)^\top$.  For feet
$f_{L,R}=(0,\mathord\pm0.105,0)^\top$, define
$\chi_{L,R}=\|p-f_{L,R}\|^2$ and
$s_z(u)=0.03+0.97/[1+\exp((u-0.770)/0.006)]$.  The contact observation is
\begin{equation}\nonumber
\begin{aligned}
y_t=[&\tfrac12(\chi_L+\chi_R),(\chi_L-\chi_R)^2,p_z,\phi,\vartheta,
\cos(2\psi),\\
&s_z(p_z)p_x,s_z(p_z)p_y,s_z(p_z)\sin\psi]^\top+\zeta_t.
\end{aligned}
\end{equation}
The known IMU input follows a smooth $0.35$-Hz attitude reference with
roll--pitch--yaw amplitudes $(4^\circ,5^\circ,3^\circ)$ and a $1.4$-s,
$7.5$-cm squat.  Its nominal motion sets the initial mean; as in the localization
experiment, diagonal initial, process, and measurement covariances are used,
with complete values provided in the reproducible configuration.

This experiment tests whether NANO-M can preserve the horizontal-position and
yaw hypotheses created by the early permutation-invariant foot statistics
until labeled support cues resolve them.  The simulated motion remains inside
a physically plausible support region, and its linearized observability matrix
has rank nine.  Figure~\ref{fig:contact_component_rmse} shows that $N=8$ gives
the lowest horizontal error and avoids the large yaw error of $N=1$; its
aggregate RMSE is $0.0275$, compared with $0.0287$ for the best GSF and $0.0315$
for $N=1$.  Hence the mixture is useful even though the posterior eventually
becomes unimodal; it also gives the lowest NLL, $-3.09$.

Figure~\ref{fig:contact_iteration_convergence} first isolates one fixed update.
A 250,000-sample importance reference (effective sample
size 208,000) resolves two modes in $(p_x,\psi)$; $N=2$ follows both, whereas
$N=1$ can only compromise between them.  These diagnostic updates share the
same predictive target and are not included in the Monte Carlo statistics.

Figure~\ref{fig:contact_recursive} shows the recursive consequence on
paired run 137 using an independent SIR reference.  The single Gaussian first
selects the lower branch, so later updates cannot recover the missing upper
branch and its yaw error remains $0.436$ rad at $t=6$.  With $N=2$, both
hypotheses survive prediction and later measurements select the upper branch,
reducing the error to $0.002$ rad.

\subsection{Parameter Ablations}

We vary one parameter at a time on the same full 200-by-200 paired
datasets.  For the component-count ablation, all optimizer parameters are
fixed to the corresponding main-experiment values.  For the iteration
ablation, the column index $i$ denotes the final inner iterate in
\eqref{eq.NGD-update}; $N=8$ and all other parameters are fixed.  The $N=1$
entries therefore coincide
with the NANO-M ($N=1$) rows in Table~\ref{tab:main_results}.

\begin{table}[!t]
  \centering
  \caption{Full-state RMSE versus component count.  Bold marks the best value.}
  \label{tab:component_ablation}
  \footnotesize
  \begin{tabular}{lrrrr}
    \toprule
    System & $N=1$ & $N=2$ & $N=4$ & $N=8$ \\
    \midrule
    Humanoid localization & 0.0544 & 0.0288 & 0.0281 & \textbf{0.0280} \\
    Humanoid contact & 0.0315 & 0.0284 & \textbf{0.0273} & 0.0275 \\
    \bottomrule
  \end{tabular}
\end{table}

\begin{table}[!t]
  \centering
  \caption{Full-state RMSE versus final inner iteration.  Bold marks the best
  value.}
  \label{tab:iteration_ablation}
  \footnotesize
  \begin{tabular}{lrrr}
    \toprule
    System & $i=1$ & $i=2$ & $i=3$ \\
    \midrule
    Humanoid localization & 0.0291 & 0.0283 & \textbf{0.0280} \\
    Humanoid contact & 0.0277 & \textbf{0.0275} & \textbf{0.0275} \\
    \bottomrule
  \end{tabular}
\end{table}

Table~\ref{tab:component_ablation} shows that localization gains most from $N=1$ to
$N=2$, while humanoid contact is already best at $N=4$.  We retain $N=8$ only
to match the GSF capacity.  Table~\ref{tab:iteration_ablation} shows
negligible gains beyond the second iteration.

\section{Conclusion}\label{sec:conclusion}

This paper developed NANO-M, extending natural gradient Bayesian filtering
from a single Gaussian to finite MOGs.  The prediction analysis replaces the
intractable mixture projection with a separable surrogate whose optimizer
preserves the weights and performs componentwise moment matching, while its
gap bound identifies when independent propagation remains faithful to the
full mixture objective.  For the measurement update, the joint state and
component label Fisher geometry yields well-defined, block-structured natural
gradients for component means, covariances, and weights despite singularities
of the marginal mixture parameterization.  The resulting update admits closed
form recursions and local monotone descent, stationary accumulation points,
sublinear stationarity, and local linear convergence under gradient
domination.  Experiments verify exact Kalman reduction in the linear--Gaussian
setting and show that multimodal representation improves RMSE and posterior
NLL on nonlinear benchmarks relative to NANO-M ($N=1$) and matched GSF
baselines.  The current method uses a fixed number of components, and its
convergence analysis is limited to the inner iteration at a single filtering
time.  Future work will address adaptive component birth and merging, as
well as error propagation across filtering time.

\bibliographystyle{IEEEtran}
\bibliography{ref}

\end{document}